\documentclass[letterpaper]{article} 
\usepackage{aaai2027}  
\usepackage[hyphens]{url}  
\usepackage{graphicx} 
\usepackage{natbib}  
\usepackage{caption} 
\usepackage{amsfonts}
\usepackage{algorithm}
\usepackage{algorithmic}
\usepackage{newfloat}
\usepackage{listings}
\DeclareCaptionStyle{ruled}{labelfont=normalfont,labelsep=colon,strut=off} 
\floatstyle{ruled}
\newfloat{listing}{tb}{lst}{}
\floatname{listing}{Listing}
\usepackage{multirow}
\usepackage{arydshln}
\usepackage{amsmath}
\usepackage{booktabs}
\usepackage{tcolorbox} 
\usepackage{varwidth} 
\tcbuselibrary{breakable} 
\tcbuselibrary{skins} 
 \usepackage{listings}
\usepackage{amsmath}
\title{Advancing Multimodal Large Language Models for Oracle Bone Inscription Interpretation via Grounded Chain-of-Thought}
\author {
    Zijian Chen\textsuperscript{\rm 1,\rm 2},
    Wenjie Hua\textsuperscript{\rm 3},
    Tingzhu Chen\textsuperscript{\rm 1}\corresponding,
    Wenjun Zhang\textsuperscript{\rm 1},
    Guangtao Zhai\textsuperscript{\rm 1,\rm 2}\corresponding
}
\affiliations {
    \textsuperscript{\rm 1}Shanghai Jiao Tong University \quad
    \textsuperscript{\rm 2}Shanghai Artificial Intelligence Laboratory \\
    \textsuperscript{\rm 3}Georgetown University\\
}

\begin{document}

\maketitle

\begin{abstract}
Accurate Oracle Bone Inscriptions (OBI) interpretation often involves progressive visual focusing and contextual reasoning, characteristics commonly observed in expert workflows. 
While recent Multimodal Large Language Models (MLLMs) demonstrate promising OBI understanding capabilities, their holistic perception paradigm tends to process the entire rubbing as a monolithic visual input, overlooking the intrinsic reading order of the inscribed characters.
To address this problem, we construct OBI-GCoT, a large-scale grounded Chain-of-Thought (CoT) dataset for advancing MLLMs on OBI understanding tasks, which comprises 17,491 OBI rubbings with over 181k character-level annotations, featuring intermediate bounding boxes, punctuation, and reading orders highlighting key grammars essential for interpreting OBI sentences.
Based on this, we build an instruction-tuning corpus with diverse step-wise reasoning styles as the intuitive basis for improving MLLMs' interpretation performance.
Importantly, we propose OBIVR, a multi-stage training framework that models expert-style OBI interpretation by progressively attending to and rearranging OBI context regions.
Extensive experiments demonstrate that our framework significantly outperforms cutting-edge MLLMs, achieving nearly doubled performance gain across multiple OBI tasks. These results validate the potential of OBI-GCoT and OBIVR in facilitating the development of trustworthy AI-assisted OBI interpretation systems.
Dataset and code will be available at \url{https://github.com/OBI-Future/OBI-GCoT}.
\end{abstract}


\section{Introduction}
As the earliest known writing system in China, Oracle Bone Inscriptions (OBI) are not only invaluable treasures for the study of Shang Dynasty social history and anthropology, but also crucial testimonies to the evolution of Chinese characters and early human cognitive systems. Among over 4,500 excavated OBI characters, nearly two-thirds of them remain undeciphered due to their physical sparsity, unbalanced distribution, lack of context, and high morphological variability.

Recent artificial intelligence techniques have made significant progress in facilitating the decipherment of OBI \cite{chen2026oracle,liu2026alphaoracle,li2026chronicles}. However, existing studies predominantly focus on single-character level image classification \cite{wang2024dataset}, object detection \cite{xing2019oracle,huang2019obc306}, or simple image-to-text mapping \cite{hu2025component}, detached from the authentic scenarios of interpreting excavated OBI fragments. 
Current representative OBI datasets are also mainly designed for single-character processing.
For example, Oracle-AYNU \cite{zhang2019oracle} and Oracle-50k \cite{han2020self} constitute benchmark datasets for early OBI classification and retrieval tasks, covering tens of thousands of instances with imbalanced instances per category.
The even larger HUST-OBC dataset \cite{wang2024open}, while containing over 0.14M images with thousands of deciphered and undeciphered character categories, still centers on cropped and denoised isolated characters or handwritten replicas.
Recent datasets, such as OracleSem \cite{jiang2024oraclesage} and PictOBI-20k \cite{chen2026pictobi} designed to evaluate the abilities of Multimodal Large Language Models (MLLMs) in OBI understanding, have also been limited to single-character analysis and lack sentence-level interpretive annotations. 

\begin{figure}[t]
\centering
\includegraphics[width=1\columnwidth]{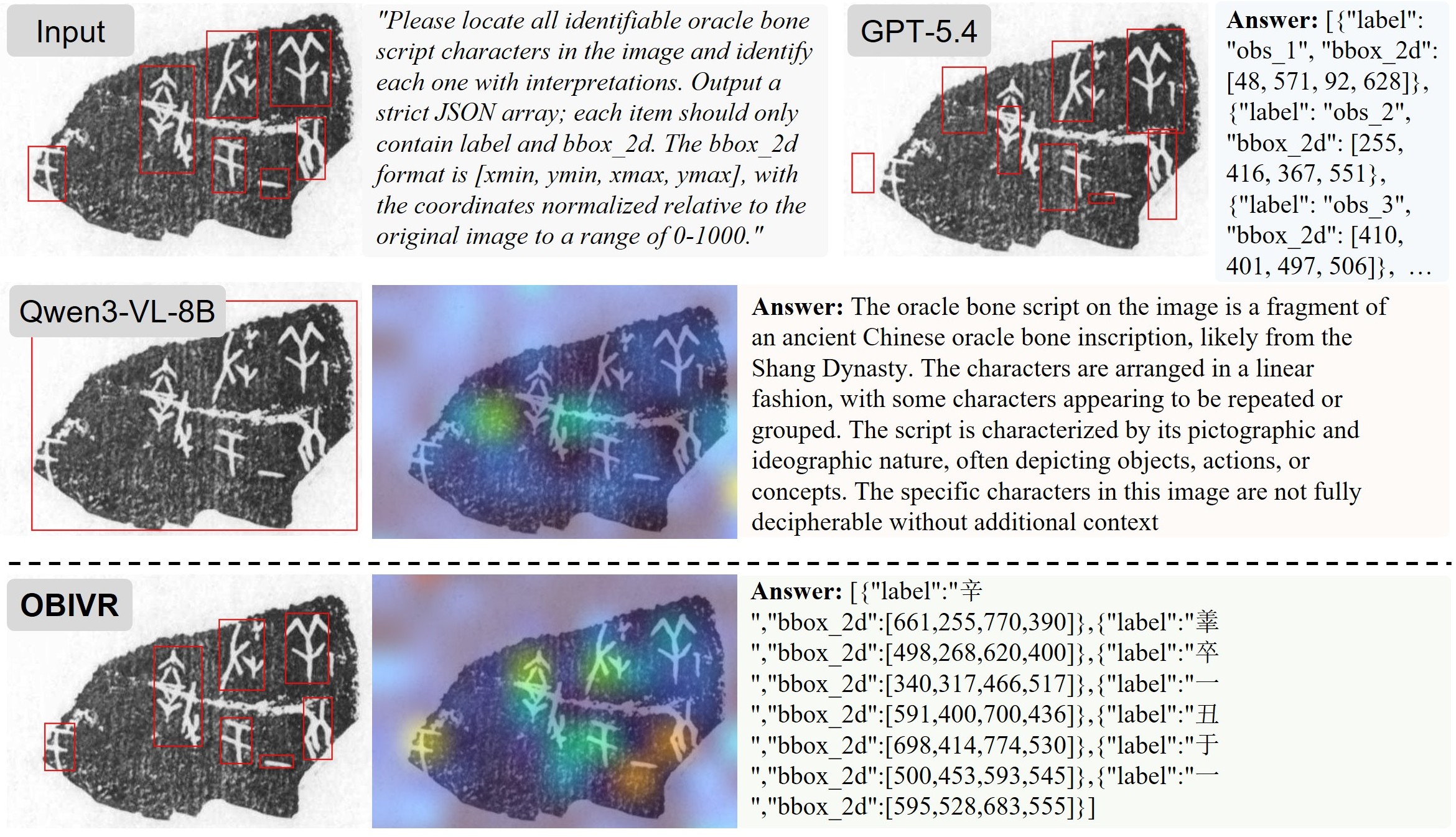}
\caption{Comparison of the proposed OBIVR and general-purpose MLLMs in rubbing-level OBI perception. We speculate that the primary reason MLLMs fail to understand OBI is their inability to perceive it. OBIVR achieves accurate OBI character identification through systematic visual grounding.} 
\label{intro}
\end{figure}

\begin{figure*}[t]
\centering
\includegraphics[width=1\textwidth]{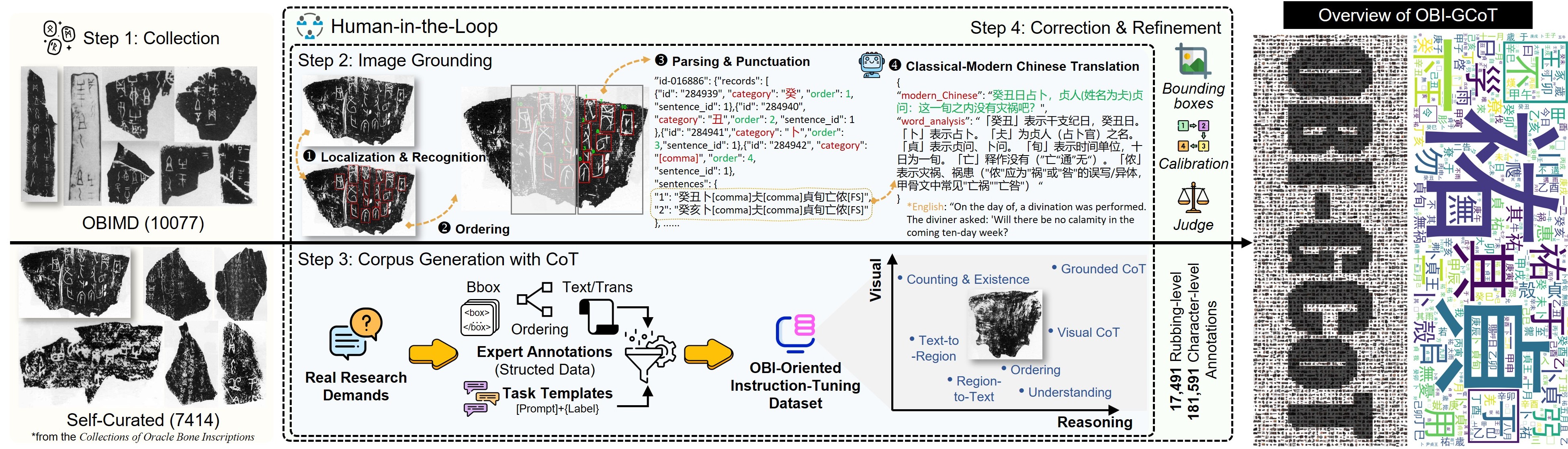} 
\caption{The construction pipeline of OBI-GCoT, containing four steps: 1) Source Content Collection, where we curate sentence-level OBI rubbings and handprinted materials from authentic books and existing OBI datasets; 2) OBI Image Grounding, which applies a semi-automated pipeline for bounding box, category, reading order, and interpretation annotation; 3) Corpus Generation, where we design 7 visual-reasoning tasks with LLM-enhanced context; and 4) Correction and Refinement, where human experts conduct rigorous verification and refinement using domain knowledge. The right part includes a thumbnail of OBI-GCoT and a wordcloud of OBI sentences in classical Chinese form.}
\label{pipeline}
\end{figure*}

To practically decipher unknown OBI characters, relying solely on isolated visual features is insufficient. Real-world expert interpretation is a highly contextual process that heavily depends on grammatical structures and coherence within complete sentences. 
However, there is a critical void in both datasets and methodologies tailored for sentence-level OBI analysis, bottlenecking the transition from character-level interpretation to genuine whole rubbing decipherment. 
Recent ancient text benchmarks, e.g., OBI-Bench \cite{chen2025obi} and Chronicles-OCR \cite{li2026chronicles}, have demonstrated the potential of MLLMs in interpreting OBI, yet exhibit poor performance when tasked with full-text interpretation of OBI rubbings (Fig. \ref{intro}). This limitation can be attributed to the absence of domain-specific knowledge during their alignment phase, resulting in MLLMs struggling to perceive the unique and highly variable spatial structures of OBI, particularly the intricate layout and non-standardized reading orders.

Therefore, there is a pressing need to develop models that can handle contextual, dynamic focused visual inputs, while providing more interpretable stages of reasoning to enhance the efficacy and applicability of MLLMs in OBI interpretation.
To mimic expert-like reasoning behaviors, models need to identify OBI character regions containing essential visual details and dynamically associate context area, which current MLLMs struggle with, leading them to guess and hallucinate.

To address these challenges, we build OBI-GCoT, a large-scale visually-grounded chain-of-thought (CoT) OBI dataset by annotating each OBI rubbings in character-sentence level with bounding boxes, reading orders, punctuation, classical Chinese, and modern Chinese interpretations. Based on this, we generate over 240k OBI-oriented question-answer corpus with progressive reasoning styles.
This corpus is designed to instruct the MLLM in a logical, step-by-step process to identify the OBI character regions and provide the interpretation.
Upon this dataset, we propose OBIVR, a novel pipeline that unleashes the visual CoT reasoning ability of MLLMs, where the model is first trained to identify fine-grained OBI writing evidence, then to construct character-by-character multimodal rationale, and ultimately to align the generated rationales with task-specific answers through staged instruction tuning and reasoning-aware optimization.

To summarize, our contributions are as follows:
\begin{itemize}
\item We construct OBI-GCoT, the first grounded CoT dataset for OBI visual reasoning, and its corresponding instruction tuning corpus, providing a structured basis for training MLLMs in this domain and filling a critical gap.
\item We propose OBIVR, a multi-stage training pipeline that progressively equips MLLMs with sentence-level OBI interpretation ability by learning glyph perception, reading-order-aware understanding, and evidence-grounded interpretive reasoning.
\item Extensive experiments show that OBIVR not only significantly outperforms existing MLLMs, but achieves breakthroughs in sentence-level OBI understanding and visual localization accuracy, providing a new technical pathway for building trustworthy OBI AI systems.
\end{itemize}

\begin{figure*}[t]
\centering
\includegraphics[width=1\textwidth]{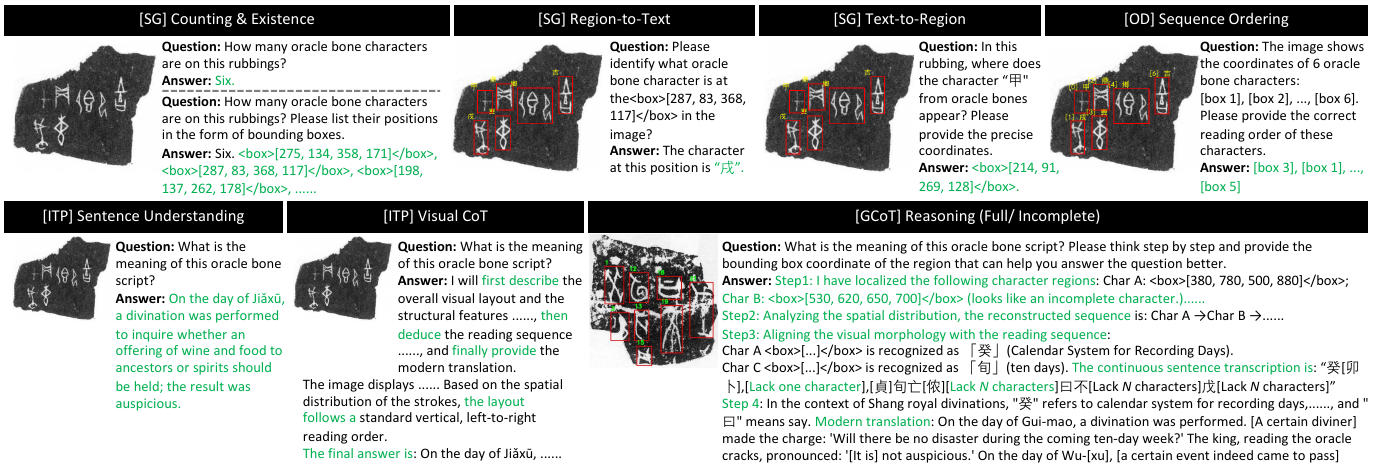}
\caption{OBI-GCoT contains four distinct styles of contextual descriptions, including spatial grounding (SG), ordering (OD), interpretation (ITP), and grounded CoT reasoning (GCoT). We have marked distinctive contents for each type in green font.}
\label{visualization}
\end{figure*}

\section{Related Work}
{\bf OBI Dataset.}
The development of OBI datasets has transitioned from small-scale isolated character collections to complex multimodal benchmarks \cite{chen2026oracle}. Early digitalization efforts, such as OBC306 \cite{huang2019obc306} and Oracle-MNIST \cite{wang2024dataset}, primarily focused on isolated character recognition.
Subsequently, larger-scale datasets like HWOBC \cite{li2020hwobc} and HUST-OBC \cite{wang2024open} significantly expanded the vocabulary to train robust supervised models. 
More recently, the advent of MLLMs has shifted the data paradigm toward visual reasoning and semantic decipherment. 
Notably, OBI-Bench \cite{chen2025obi} and Oracle-Bench \cite{qiao2025v} provided multimodal evaluation frameworks for assessing models across various perceptual granularities on OBIs, while PictOBI-20k \cite{chen2026pictobi} was introduced to evaluate the pictographic reasoning capabilities of MLLMs. 

\noindent
{\bf OBI Understanding and Interpretation.}
Early OBI processing approaches primarily utilized object detection techniques and neural networks for single-character localization and classification \cite{xing2019oracle,yue2022dynamic,fujikawa2023recognition}. 
Later studies \cite{hu2024component,hu2025component,luo2026stroke} leveraged stroke-based or component-assisted perception to enhance zero-shot and few-shot recognition. 
Recently, generative AI has been integrated to improve model interpretability and tackle the challenge of discovering undeciphered characters \cite{guan2024deciphering,li2025mitigating}.
Currently, direct-prompting strategies applied to MLLMs fall short in real-world scenarios and suffer severe visual hallucinations when processing full OBI rubbings, as they lack prior knowledge of ancient layout topologies \cite{chen2025obi}.

\noindent
{\bf Visual Content Grounding.} 
Benefiting from the pre-trained MLLMs with strong zero-shot transferability, localizing objects of arbitrary categories using natural language has become highly promising \cite{bai2025qwen3,gemini25pro,xu2025mc}.
Frameworks such as Visual CoT \cite{shao2024visual} and Grounded CoT \cite{wu2026grounded} further instruct MLLMs to explicitly output intermediate spatial coordinates during reasoning, effectively mitigating visual hallucinations. 
VPP-LLaVA \cite{tang2026visual} incorporates position-aware queries to support fine-grained localization.
Although these methods excel in generic domains, their adaptation to highly unconstrained and densely populated visual contexts remains largely unexplored.

\section{OBI-GCoT Dataset}
In this section, we introduce the construction pipeline of OBI-GCoT (Fig. \ref{pipeline}). We first outline the data source, followed by a three-stage human-in-the-loop annotation pipeline. Finally, we present the distribution and the statistics of OBI-GCoT.

\subsection{Data Construction}
\label{dataset:1}

\noindent
{\bf Step 1: Source Content Collection.}
Our goal is to address sentence-level visual reasoning and semantic interpretation on full OBI rubbings. Thus, we meticulously curate the image pool by utilizing the OBIMD dataset \cite{li2026obimd} and the canonical OBI book, {\it Collections of Oracle Bone Inscriptions} \cite{guomoruo}, which serves as the most comprehensive compilation among the oracle bone scholarship.
Unlike conventional OBI datasets \cite{huang2019obc306,han2020self,wang2024open,chen2026pictobi}, we emphasize ordered visual reasoning tasks in real-world decipherment scenarios and collect a more contextually relevant set of images with various sizes and patterns.
In total, we collected 10,077 and 7,414 rubbing images from the above materials, respectively.

\begin{table*}[t]
  \centering
  \resizebox{1\linewidth}{!}{\begin{tabular}{lccccccccc}
    \toprule
    \multirow{2}{*}{\bf Source Dataset} &\multicolumn{2}{c}{\bf \# Rubbings}  &  \multirow{2}{*}{\bf Avg Reso.} &\multirow{2}{*}{\bf \# BBox} &\multirow{2}{*}{\bf \# Sentences}   &\multirow{2}{*}{\bf \# Class}   &  \multirow{2}{*}{\bf \# Avg/Max Character}& \multirow{2}{*}{\bf \# Avg. Modern Ch.}& \multirow{2}{*}{\bf Remark} \\
    \cmidrule{2-3}
   &Full&Incomplete&& &&& &&  \\
   \midrule
OBIMD (n=10,077)&9,033&1,044&518$\times$842&115,319&21,941 &1,578&4.28/39&148.36& Facsimile \\
Self-Curated (n=7,414)&2,042&5,372&697$\times$903&66,272&18,851&1,787 &4.89/46& 183.23& Punctuation \\
\midrule
OBI-GCoT (n=17,491)&11,075&6,416&594$\times$868&181,591& 40,792&2,902&4.56/46& 161.44&Corpus \\
    \bottomrule
  \end{tabular}}
  \caption{Parameters of the OBI-GCoT dataset. `Full' and `Incomplete' count the completeness of sentence semantics. `Modern Ch.' denotes the length of the generated modern Chinese explanations. The dataset consists of two source datasets and constitutes the most comprehensive sentence-level OBI annotation available at present. More details of remarks are in the Appendix.}
  \label{table-statistics}
\end{table*}

\noindent
{\bf Step 2: OBI Image Grounding.}
As shown in Fig. \ref{pipeline}, the image grounding process involves both visual and linguistic annotators. We invited 38 experienced OBI experts, each holding a bachelor's or master's degree in a Chinese major, and 12 senior experts with decades of experience.
First, the experts are told to perform precise localization and recognition that draw bounding boxes ({\it bbox}) for each visible OBI character, establishing the foundational visual grounding coordinates for further perception.
Second, we instruct experts to annotate the sequential reading trajectories as syntactic priors into the visual data.
Then, the experts conduct parsing and punctuation to check the completeness of the sentence structure (e.g., {\it whether there exists a missing character}) and insert structural marks, e.g., comma, colon, or full stop, to enhance the accuracy of interpretation.
For the final linguistic annotations, we employ Qwen 3.7-Plus \cite{qwen37plus}, known for its robust classical Chinese understanding and translation abilities \cite{chen2025benchmarking}.
Specifically, for the OBIMD part, we reuse their images and annotations, such as bounding boxes, classes, and character sequences, to aid in building our dataset. The entire annotation process took over a year.
Through these steps, we build a high-quality database that aligns visual topographies with structured semantic logic for grounded CoT training on OBIs.

\begin{figure}[t]
\centering
\includegraphics[width=1\columnwidth]{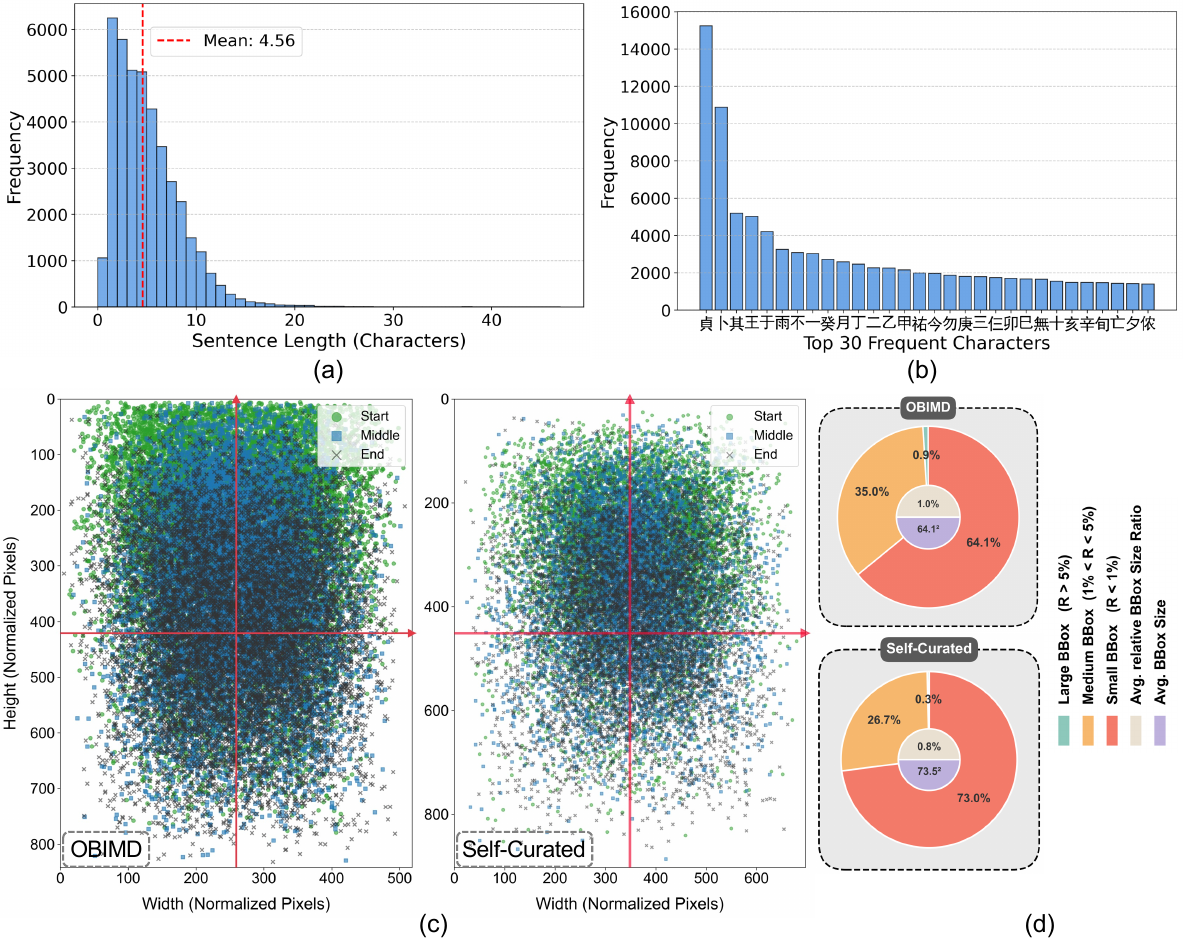}
\caption{Statistical analysis of OBI-GCoT dataset: a) length distribution of OBI sentences, b) frequency of OBI characters, c) reading trajectory, d) CoT bbox distribution, average bbox size, and average relative size of bbox area $R$.}
\label{statistic}
\end{figure}

\noindent
{\bf Step 3: Task-Guided Question-Answer Generation.}
After obtaining the fine-grained annotations for each OBI rubbing, we construct a diverse instruction-tuning corpus categorized into four progressive reasoning styles, shown in Fig. \ref{visualization}. 
First, spatial grounding (SG) assesses foundational OBI perception ability via existence, region-to-text, and text-to-region tasks, which utilize bboxes and character classes for both forward and backward QA.
Second, to address the unique topological grammar of OBI, the sequence ordering (OD) task requires the model to deduce the correct reading sequence given a set of disordered bboxes.
The interpretation (ITP) task not only focuses on semantic translation but also extends the common VQA with more detailed answer cues, which is more related to knowledge reasoning.
The ultimate grounded CoT (GCoT) task integrates the above operations into an explicit, step-by-step rationale.
Crucially, to reflect real-world archaeological degradation, our generation explicitly adheres to the principle of handling unknowns. We strategically incorporate data markers (e.g., [{\it lack 1/N characters}] and [{\it comma}]) within the reasoning paths to prevent model hallucination.

\begin{figure*}[t]
\centering
\includegraphics[width=1\textwidth]{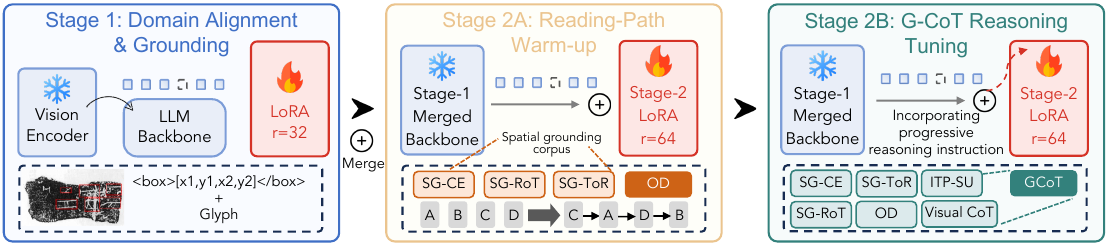} 
\caption{Overview of OBIVR.}
\label{OBIVR}
\end{figure*}

\noindent
{\bf Step 4: Correction and Refinement.}
Given that the entire annotation pipeline is human-in-the-loop, any human error may inject noise into the dataset and degrade its overall quality. 
Thus, to ensure correctness, further human inspection and objective evaluations are conducted.
During OBI character localization, we perform specialized pre-training for all annotators and randomly introduce inspection for \texttt{IoU} checks and eligibility. 
For ordering and translation examination, we apply a blind dual-review with literature-assisted (e.g., authentic OBI book edited by Liu et al. \cite{liu2005han} and Huang et al. \cite{huangtianshu}) cross-checking to avoid hallucinations in descriptions and ensure accuracy, where senior experts supplement, correct, and refine interpretations. More details are in the supplementary material.

\subsection{Dataset Statistics}
We provide a visualization of the data statistics in Fig. \ref{statistic} and report some parameters in Tab. \ref{table-statistics}. As shown, the length of all annotated OBI sentences ranges from 1 to 46 words, with an average of 4.56, and the character frequency exhibits long-tailed distribution. The {\it Top-1} and {\it Top-2} frequent characters (``zhen'' and ``bu'' in Chinese Pinyin) support the conclusion that OBIs were mainly used for divination.
Furthermore, for visualizing the reading trajectory, we project bounding boxes of varying dimensions into a unified, scale-invariant spatial domain based on the dataset's average resolution (Fig. \ref{statistic}(c)). 
We visualize the center points of the bounding boxes of the first character, the middle character and the last character of each OBI sentence respectively. 
The scatter plot reveals pronounced hierarchical clustering and directional drift among the start, middle, and end points.
Their boundaries demonstrate the top-down writing style of OBI, indicating a spatial formatting convention for ancient Chinese text.
Meanwhile, the overall distribution shape mirrors the actual physical form of oracle bone writing materials, exhibiting a characteristic top-wide, bottom-narrow morphology. The data are approximately uniformly distributed across all four quadrants, showing the comprehensiveness of our data collection.
In Fig. \ref{statistic}(d), we partition the bboxes into three groups and set 1\% and 5\% as thresholds.
The distribution indicates that most annotated OBI regions, occupy only a small portion of the entire image, highlighting the importance of identifying these tiny areas to enhance performance.

\section{OBIVR: OBI-Oriented Visual Reasoning}
Along with the OBI-GCoT dataset, we also propose a visual reasoning framework for enhancing MLLMs' ability in OBI interpretation, named {\bf OBIVR}. In this section, we elaborate on the framework and illustrate the pipeline in Fig. \ref{OBIVR}.

\begin{figure}[t]
\centering
\includegraphics[width=\columnwidth]{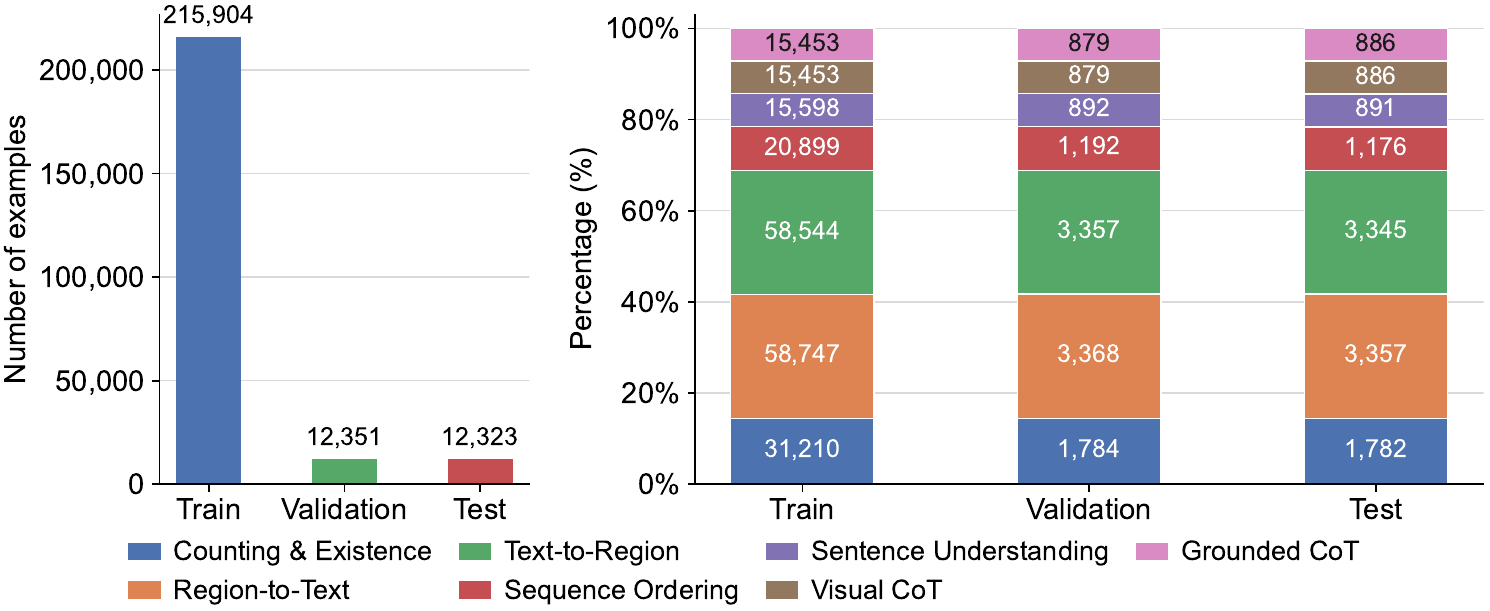} 
\caption{Composition of OBI-GCoT-based training, validation, and testing corpus.}
\label{corpus_statistic}
\end{figure}

\subsection{Overview}
OBIVR presents a progressive visual reasoning framework that bridges character-level OBI grounding and inscription-level interpretation through explicit expert reading-path supervision. It features: (1) a domain-aligned grounding stage, which adapts the vision-language backbone to OBI morphology and establishes region-character correspondence; and (2) a reading-guided reasoning stage, which reconstructs the interpretation order from an unordered region and jointly generates the region identifier, bounding boxes, and recognized glyph at each interpreting step.

\begin{table*}[t]
\renewcommand\arraystretch{1.3}
\belowrulesep=0pt\aboverulesep=0pt
  \centering
  \resizebox{1\linewidth}{!}{\begin{tabular}{l|ccccccccc|cccc}
    \hline
    \multirow{2}{*}{\bf Model (\textit{Proprietary\&Open-Source})}     & \multicolumn{9}{c|}{\bf OBI-GCoT (test)}& \multicolumn{4}{|c}{\bf YinQiWenYuan} \\
    \cmidrule{2-10} \cmidrule{11-14}
&$\mathrm{mIoU^{50}_{loc}}$&$\mathrm{F1^{50}_{loc}}$&$\mathrm{Acc^{50}_{loc}}$&$\mathrm{F1^{50}_{Joint}}$&$\mathrm{mIoU^{75}_{loc}}$&$\mathrm{F1^{75}_{loc}}$&$\mathrm{Acc^{75}_{loc}}$&$\mathrm{F1^{75}_{Joint}}$&$\mathrm{MAE}_{cnt}$&$\mathrm{mIoU^{50}_{loc}}$&$\mathrm{F1^{50}_{loc}}$&$\mathrm{mIoU^{75}_{loc}}$&$\mathrm{F1^{75}_{loc}}$\\
    \hline
    GPT-4o \cite{hurst2024gpt}&0.608&0.013&0.014&0.000&0.778&0.001&0.000&0.000&3.94&0.574&0.017&0.782&0.000 \\
    GPT-5.4 \cite{gpt54}&0.591&0.054&0.017&0.001&0.786&0.002&0.167&0.000&2.59&0.589&0.041&0.804&0.001 \\
    Gemini 2.5 Flash \cite{comanici2025gemini}&0.641&0.041&0.011&0.000&0.816&0.006&0.000&0.000&6.32&0.658&0.065&0.816&0.013 \\
    Gemini 3.1 Pro \cite{gemini31pro}&0.724&0.618&0.084&0.052&0.835&0.272&0.088&0.024&2.04&0.716&0.562&0.824&0.223 \\
    Claude Opus 4.7 \cite{claude47opus}&0.589&0.014&0.051&0.001&0.812&0.001&0.000&0.000&3.60&0.596&0.015&0.813&0.001 \\
    \hline
    GLM-5V-Turbo \cite{zeng2026glm}&0.703&0.568&0.047&0.028&0.822&0.202&0.031&0.006&2.62&0.683&0.332&0.813&0.089 \\
    MiniMax-M3 \cite{minimaxm3}&0.582&0.032&0.030&0.001&0.790&0.001&0.000&0.000&3.14&0.581&0.019&0.775&0.000 \\
    Kimi-K2.6 \cite{kimi26}&0.633&0.006&0.174&0.001&0.792&0.001&0.000&0.000&7.99&0.614&0.042&0.808&0.005\\
    Qwen3.5-397B-A17B \cite{qwen35}&0.687&0.333&0.057&0.019&0.823&0.103&0.047&0.005&3.86&0.674&0.324&0.809&0.080 \\
    Qwen3-VL-32B \cite{bai2025qwen3}&0.686&0.417&0.068&0.028&0.819&0.129&0.057&0.007&4.12&0.693&0.373&0.817&0.122 \\
    Qwen3-VL-8B \cite{bai2025qwen3}&0.680&0.051&0.005&0.000&0.819&0.015&0.000&0.000&7.10&0.673&0.061&0.829&0.014 \\
    \hline
    {\bf OBIVR (Ours)}&{\bf 0.744}&{\bf 0.721}&{\bf 0.632}&{\bf 0.456}&{\bf 0.838}&{\bf 0.372}&{\bf 0.708}&{\bf 0.264}&{\bf 1.50}&{\bf 0.742}&{\bf 0.708}&{\bf 0.832}&{\bf 0.368} \\
    \hline
   \end{tabular}}
  \caption{Comparison of different MLLMs on OBI recognition benchmarks. Superscripts $50$ and $75$ denote IoU thresholds of 0.5 and 0.75, respectively. Since the YinQiWenYuan dataset does not provide class labels, we only report the localization results.}
  \label{exp::recognition}
\end{table*}

\subsection{Two-Stage Training Curriculum}
\noindent
{\bf Domain Alignment and Grounding.}
The first stage adapts the pretrained model to the morphology and spatial distribution of OBI characters. 
Since bounding boxes are serialized in the normalized \(0\)--\(1000\) coordinate space, localization and recognition can be learned through the native autoregressive interface without introducing an extra
object-detection head:
\begin{equation}
\mathcal{L}_{\mathrm{S1}}=-\mathbb{E}_{(I,Q,Y)\sim\mathcal{D}_{\mathrm{g}}}\left[\sum_{\ell=1}^{|Y|}
\log p_{\theta_1}\left(y_{\ell}\mid I,Q,y_{<\ell}\right)\right],
\end{equation}
where $I$, $Q$, and $Y$ denote the OBI rubbing image, instruction, and response, respectively. $\mathcal{D}_{\mathrm{g}}$ indicates the grounding and recognition samples in Stage-1 training. The conditional probability $p_{\theta_1}\left(y_{\ell}\mid I,Q,y_{<\ell}\right)$ represents the probability of generating the target token \(y_{\ell}\), conditioned on the OBI image, the instruction, and all preceding target tokens \(y_{<\ell}\).
After Stage-1, the adapted weights are merged with the backbone to obtain the domain-aligned initialization for Stage-2. This design avoids requiring the reasoning stage to learn low-level OBI perception and high-level
interpretation simultaneously.

\noindent
{\bf G-CoT Reasoning Tuning.}
Stage-2 extends character-level grounding to inscription-level reasoning. We construct a multitask corpus consisting of seven complementary task families, as illustrated in Fig. \ref{visualization} and Fig. \ref{corpus_statistic}:
\begin{equation}
\begin{aligned}
\mathcal{T}=
\{&
\text{SG\textsubscript{CE}},
\text{SG\textsubscript{RoT}},
\text{SG\textsubscript{ToR}},
\\
&
\text{OD},
\text{ITP\textsubscript{SU}},
\text{ITP\textsubscript{VCoT}},
\text{GCoT}
\}.
\end{aligned}
\label{eq:stage2_tasks}
\end{equation}
The first three task families reinforce object-level perception and bidirectional region-glyph correspondence. OD explicitly teaches the model to recover an expert reading path from an unordered set of
candidate regions. ITP\textsubscript{SU} offers direct semantic supervision, while ITP\textsubscript{VCoT} encourages layout-aware interpretation without explicit region binding. Finally, GCoT integrates
localization, recognition, ordering, transcription, and interpretation into a single spatially grounded reasoning trajectory. Specifically, we organize Stage-2 into two phases. First, the model is trained on set $\{\text{SG\textsubscript{CE}},\text{SG\textsubscript{RoT}},\text{SG\textsubscript{ToR}},\text{OD}\}$ with a higher sampling weight on the OD task as a reading-path warm-up. Then, training resumes from Phase-A's checkpoint using all seven tasks.
For each task type \(\tau\in\mathcal{T}\), let \(\mathcal{D}_{\tau}\) denote its task-specific training set and
\(\lambda_{\tau}\) is sampling weight. The overall Stage-2 objective is
\begin{equation}
\mathcal{L}_{\mathrm{S2}}
=
\sum_{\tau\in\mathcal{T}}
\lambda_{\tau}
\,
\mathbb{E}_{(I,Q,Y)\sim\mathcal{D}_{\tau}}
\left[
\ell_{\mathrm{AR}}(\theta_2;I,Q,Y)
\right],
\label{eq:stage2_objective}
\end{equation}
This formulation preserves the original multimodal generation architecture while enabling interpretable spatial trajectories at inference.
Notably, OBIVR avoids any path-specific loss, encoding reading-path supervision directly into the autoregressive target via other prepositive OBI grounding tasks.

\begin{table}[t]
\renewcommand\arraystretch{1.3}
\belowrulesep=0pt\aboverulesep=0pt
  \centering
  \resizebox{1\linewidth}{!}{\begin{tabular}{lcccccc}
    \toprule
    {\bf Training/Testing} &$\mathrm{mIoU^{50}_{loc}}$&$\mathrm{F1^{50}_{loc}}$&$\mathrm{F1^{50}_{Joint}}$&$\mathrm{mIoU^{75}_{loc}}$&$\mathrm{F1^{75}_{loc}}$&$\mathrm{F1^{75}_{Joint}}$\\
    \midrule
    OBIMD/Self-curated&0.757&0.694&0.347&0.832&0.405&0.232\\
    Self-curated/OBIMD&0.716&0.661&0.286&0.827&0.270&0.127\\
    OBI-GCoT/Self-curated&0.772&0.754&0.480&0.846&0.469&0.337\\
    OBI-GCoT/OBIMD&0.722&0.697&0.438&0.829&0.302&0.211 \\
    \midrule
    \midrule
    {\bf Training/Test} &\multicolumn{3}{c}{$C_{\text{type}}$}&\multicolumn{3}{c}{$C_{\text{instance}}$} \\
    \midrule
    OBIMD/Self-curated&\multicolumn{3}{c}{58.64\%}&\multicolumn{3}{c}{82.80\%}\\
    Self-curated/OBIMD&\multicolumn{3}{c}{50.51\%}&\multicolumn{3}{c}{79.64\%}\\
    \bottomrule
   \end{tabular}}
  \caption{Cross-dataset validation by training and testing on the two source datasets of OBI-GCoT. $C_{\text{type}}$ and $C_{\text{instance}}$ are the target coverage rate of the character class and the instance.}
  \label{cross-dataset}
\end{table}

\begin{table}[t]
\renewcommand\arraystretch{1.3}
\belowrulesep=0pt\aboverulesep=0pt
  \centering
  \resizebox{1\linewidth}{!}{\begin{tabular}{lcccc}
    \toprule
    {\bf Training/Testing} &Seen-$\mathrm{Recall^{50}_{loc}}$&OOV-$\mathrm{Recall^{50}_{loc}}$&Seen-$\mathrm{Acc^{50}_{loc}}$&OOV-$\mathrm{Acc^{50}_{loc}}$\\
    \midrule
    OBIMD/Self-curated&0.729&0.718&0.603&0.000\\
    Self-curated/OBIMD&0.639&0.639&0.544&0.000\\
    \bottomrule
   \end{tabular}}
  \caption{Analysis of seen and out-of-vocabulary characters.}
  \label{cross-dataset2}
\end{table}

\section{Experiments}

\begin{figure*}[t]
\centering
\includegraphics[width=\textwidth]{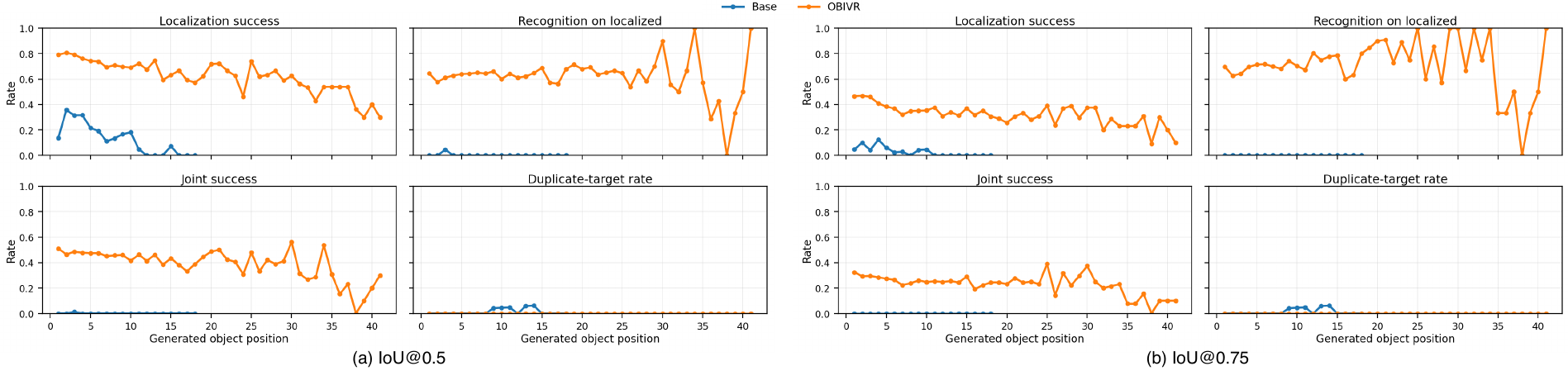} 
\caption{Inference dynamics of OBIVR and the base model Qwen3-VL-8B. ``Duplicate-target Rate'' represents that the prediction fails to identify new characters but instead repeatedly points to previously matched characters.}
\label{inference_dynamics}
\end{figure*}

\begin{table*}[t]
\renewcommand\arraystretch{1.2}
\belowrulesep=0pt\aboverulesep=0pt
  \centering
  \resizebox{1\linewidth}{!}{\begin{tabular}{l|cccc|cccc}
    \hline
    \multirow{2}{*}{\bf Model (\textit{Proprietary\&Open-Source\&OBI-Specific})}     & \multicolumn{4}{c|}{\bf OBI-GCoT (test)}& \multicolumn{4}{|c}{\bf PD-OBS (handwritten)} \\
     \cmidrule{2-9} 
&Token SS&BERTScore&LLM Judge&Human&Token SS&BERTScore&LLM Judge&Human\\
    \hline
    GPT-4o \cite{hurst2024gpt}&0.456\textsubscript{$\pm$0.122}&0.566\textsubscript{$\pm$0.041}&1.03&1410&0.416\textsubscript{$\pm$0.089}&0.598\textsubscript{$\pm$0.045}&1.69&1377\\
    GPT-5.4 \cite{gpt54}&0.519\textsubscript{$\pm$0.114}&0.547\textsubscript{$\pm$0.042}&1.08&1446&0.528\textsubscript{$\pm$0.085}&0.632\textsubscript{$\pm$0.027}&2.45&1412\\
    Gemini 2.5 Flash \cite{comanici2025gemini}&0.507\textsubscript{$\pm$0.132}&0.590\textsubscript{$\pm$0.051}&1.22&1460&0.549\textsubscript{$\pm$0.106}&0.622\textsubscript{$\pm$0.078}&2.57&1477\\
    Gemini 3.1 Pro \cite{gemini31pro}&0.547\textsubscript{$\pm$0.126}&0.595\textsubscript{$\pm$0.045}&1.33&1493&0.552\textsubscript{$\pm$0.156}&0.636\textsubscript{$\pm$0.072}&2.68&1489\\
    Claude Opus 4.7 \cite{claude47opus}&0.530\textsubscript{$\pm$0.119}&0.562\textsubscript{$\pm$0.038}&1.12&1423&\multicolumn{4}{c}{\it N/A: Triggered Claude's content security check}\\
    \hline
    GLM-5V-Turbo \cite{zeng2026glm}&0.549\textsubscript{$\pm$0.126}&0.590\textsubscript{$\pm$0.045}&1.30&1456&0.471\textsubscript{$\pm$0.116}&0.608\textsubscript{$\pm$0.058}&2.40&1468\\
    MiniMax-M3 \cite{minimaxm3}&0.512\textsubscript{$\pm$0.123}&0.569\textsubscript{$\pm$0.046}&1.18&1428&0.453\textsubscript{$\pm$0.102}&0.586\textsubscript{$\pm$0.056}&2.28&1453\\
    Kimi-K2.6 \cite{kimi26}&0.548\textsubscript{$\pm$0.133}&0.597\textsubscript{$\pm$0.047}&1.22&1488&0.501\textsubscript{$\pm$0.091}&0.624\textsubscript{$\pm$0.081}&2.56&1479\\
    Qwen3.5-397B-A17B \cite{qwen35}&0.552\textsubscript{$\pm$0.102}&0.604\textsubscript{$\pm$0.032}&1.36&1469&0.484\textsubscript{$\pm$0.114}&0.612\textsubscript{$\pm$0.093}&2.44&1462\\
    Qwen3-VL-32B \cite{bai2025qwen3}&0.528\textsubscript{$\pm$0.125}&0.598\textsubscript{$\pm$0.048}&1.25&1408&0.422\textsubscript{$\pm$0.124}&0.578\textsubscript{$\pm$0.105}&1.97&1364\\
    Qwen3-VL-8B \cite{bai2025qwen3}&0.531\textsubscript{$\pm$0.125}&0.591\textsubscript{$\pm$0.056}&1.07&1376&0.381\textsubscript{$\pm$0.107}& 0.533\textsubscript{$\pm$0.106}&1.52&1323\\
    \hline
    AlphaOracle \cite{liu2026alphaoracle}&0.671\textsubscript{$\pm$0.143}&0.722\textsubscript{$\pm$0.067}&3.39&1519&{\bf 0.791\textsubscript{$\pm$0.250}}&{\bf 0.852\textsubscript{$\pm$0.178}}&{\bf 4.56}&{\bf 1537}\\
    OracleAgent \cite{li2025oracleagent}&0.595\textsubscript{$\pm$0.107}&0.634\textsubscript{$\pm$0.082}&3.07&1512&0.593\textsubscript{$\pm$0.108}&0.695\textsubscript{$\pm$0.036}&3.34&1514\\
    \hline
    {\bf OBIVR (Ours)}&{\bf 0.803\textsubscript{$\pm$0.143}}&{\bf 0.789\textsubscript{$\pm$0.064}}&{\bf 3.58}&{\bf 1534}&0.714\textsubscript{$\pm$0.134}&0.755\textsubscript{$\pm$0.032}&4.13&1526\\
    \hline
   \end{tabular}}
  \caption{Performance comparison on OBI interpretation. Neither AlphaOracle nor OracleAgent supports autonomous questioning, as both are restricted to predefined prompts. Accordingly, we only extract the final interpretation part from their outputs. Since OracleAgent only provides a web interface, we manually extract its output. GPT-5.2 is used as the LLM judge. In human evaluation, an Elo score-based preference vote is conducted with an initial score of 1500.}
  \label{exp::interpretation}
\end{table*}

\subsection{Experimental Setup}
{\bf Datasets and Evaluation Criteria.} 
We conduct experiments on OBI recognition datasets, OBI-GCoT and YinQiWenYuan dataset \cite{yinqiwenyuan}. We use mean intersection over union ($\mathrm{mIoU}$), localization F1-Score ($\mathrm{F1_{loc}}$), accuracy ($\mathrm{Acc_{loc}}$), joint F1-Score ($\mathrm{F1_{joint}}$), and character count error ($\mathrm{MAE}_{cnt}$) as metrics.
For OBI interpretation, we further incorporate the handwritten PD-OBS dataset \cite{peng2025interpretable} for cross-form evaluation.
We apply human evaluation and objective text quality metrics, including token similarity, BERTScore \cite{zhangbertscore}, and LLM-as-a-Judge \cite{zheng2023judging}.  
In the generalization evaluation, PictOBI-20k \cite{chen2026pictobi} is used to assess visual decipherment ability.

\noindent
{\bf Baselines.} We compare OBIVR with three types of MLLMs: {\it 1) Proprietary MLLMs}, including GPT-4o \cite{hurst2024gpt}, GPT-5.4 \cite{gpt54}, Gemini 2.5 Flash \cite{comanici2025gemini}, Gemini 3.1 Pro \cite{gemini31pro}, and Claude Opus 4.7 \cite{claude47opus}; 
{\it 2) Open-source MLLMs}, including GLM-5V-Turbo \cite{zeng2026glm}, MiniMax-M3 \cite{minimaxm3}, Kimi-K2.6 \cite{kimi26}, Qwen3.5-397B-A17B \cite{qwen35}, and Qwen3-VL-\{8B, 32B\} \cite{bai2025qwen3}; 
{\it 3) OBI-specific MLLMs}, i.e., OracleAgent \cite{li2025oracleagent} and AlphaOracle \cite{liu2026alphaoracle}, that are trained on domain materials and equipped with the OBI analysis toolkit. 

\noindent
{\bf Implementation Details.}
Our OBIVR builds upon Qwen3-VL-8B \cite{bai2025qwen3}, and is optimized using a two-stage LoRA-based training process. 
In the first stage, we uses rank-32 LoRA and pre-train the model for 3 epochs with a learning rate of 1e-4 and a batch size of 16. 
For the second stage, the LoRA rank is increased to 64, and Stage-2A is trained for one epoch at 1e-4, followed by Stage-2B for 1.5 epochs at 5e-5.
We use AdamW with a cosine learning-rate schedule. Apart from proprietary models and those with large parameter sizes (>300B) that are deployed via API, all training and inference are conducted on up to 4 Nvidia H200 141 GB GPUs.

\subsection{Performance Comparison on OBI Recognition}
As shown in Tab. \ref{exp::recognition}, the OBI recognition performance varies substantially across different model vendors.
While top-tier MLLMs (e.g., Gemini 3.1 Pro and GLM-5V-Turbo) exhibit marginally acceptable localization performance, our OBIVR can notably achieve better box quality, localization coverage, and glyph recognition accuracy than all baseline models. 
On YinQiWenYuan dataset, OBIVR significantly improves the best proprietary model and open-source model by 25.9\% and 89.8\%, respectively, in terms of $\mathrm{F1}_{\mathrm{loc}}^{50}$, and surpasses its base model Qwen3-VL-8B ten times.

Moreover, we find that the performance gains across generations still struggle to bridge domain knowledge barriers. For example, upgrading from GPT-4o to GPT-5.4 increases
$\mathrm{F1}_{\mathrm{loc}}^{50}$ from 0.013 to only 0.054 on OBI-GCoT and from 0.017 to 0.041 on YinQiWenYuan. The improvement from Gemini 2.5 Flash to Gemini 3.1 Pro is substantially larger, with $\mathrm{F1}_{\mathrm{loc}}^{50}$ increasing from 0.041 to 0.618 on OBI-GCoT. Nevertheless, its character recognition accuracy and joint F1-score remain only 0.084 and 0.052, respectively.
A similar pattern is observed within the Qwen family, where Qwen3-VL-32B excels Qwen3.5-397B substantially.
This non-monotonic scaling behavior suggests that increased model capacity and generational upgrades do not necessarily translate into stronger fine-grained OBI grounding.

\subsection{Inference Dynamics Analysis}
Fig. \ref{inference_dynamics} illustrates the inference dynamics between the OBIVR and its base model. The localization success curves in both IoU settings decline as the generated object increases, resulting in a gradually fluctuating recognition rate.
However, the recognition accuracy conditioned on successful localization remains relatively stable, suggesting limited semantic degradation during early OBI character enumeration.
In addition, OBIVR maintains a zero duplicate-target rate, indicating reduced susceptibility to repetitive character loops.


\subsection{Cross-Dataset Validation} 
Despite single dataset results, we further evaluate the cross-dataset scenario for OBIVR in Tab. \ref{cross-dataset}. 
We observe that both source-specific variants achieves considerable performance on the unseen dataset, demonstrating that the proposed training framework learns domain-specialized yet transferable visual grounding capabilities.
Besides, the localization performance remain relatively consistent in both train-test settings, while the recognition joint F1 score drops dramatically.
This can largely be explained by the source–target vocabulary coverage, as shown in the lower part of Tab. \ref{cross-dataset}.
Tab. \ref{cross-dataset2} reports a close localization recall for both seen and out-of-vocabulary (OOV) OBI characters but a significant disparity in the recognition, revealing a clear decoupling between visual localization and semantic recognition, paving the way for large-scale localization-oriented pretraining.

\subsection{Performance Comparison on OBI Interpretation}
As listed in Tab. \ref{exp::interpretation}, OBIVR consistently outperforms all baselines in four metrics, except for AlphaOracle on the PD-OBS dataset, which achieves maximum Token SS and BERTScore values of 1.00, indicating potential data contamination.
We also observe that generic MLLMs perform at a similar level on OBI rubbings interpretation, with an average BERTScore of 0.583 and LLM rating of 1.20, reflecting a shared deficiency in domain expertise.
Furthermore, single-character interpretation on PD-OBS receives notably higher LLM scores than OBI-GCoT (\(p<0.001\)), highlighting that long-sentence OBI interpretation are more prone to errors.
Details of LLM judges and human evaluation are in the appendix.

\begin{table}[t]
    \centering
    \renewcommand\arraystretch{1.15}
   \resizebox{1\linewidth}{!}{\begin{tabular}{lccc}
    \hline                
        {\bf Model}&Normal&Complex&Overall\\
        \hline
        GPT-4o \cite{hurst2024gpt}&26.31&25.52&26.23\\
        GPT-5.4 \cite{gpt54}&43.76&26.20&42.02\\
        Gemini 3.1 Pro \cite{gemini31pro}&70.25&47.50&68.00\\
        \hline
        GLM-5V-Turbo \cite{zeng2026glm}&53.38&31.11&51.18\\
        MiniMax-M3 \cite{minimaxm3}&42.09&28.98&40.80\\
        Qwen3-VL-32B \cite{bai2025qwen3}&31.29&25.05&31.29\\
        Qwen3-VL-8B \cite{bai2025qwen3}&24.41&24.58&24.43\\
        \hline
        {\bf OBIVR (Ours)}&42.33&31.37&41.97\\
        \hline
    \end{tabular}}
    \caption{Accuracy (\%) on PictOBI-20k for testing the visual decipherment ability of MLLMs.}
    \label{acc:pictobi}
\end{table}

\subsection{Generalization Evaluation on Visual Decipherment}
In Tab. \ref{acc:pictobi}, we compare OBIVR with representative MLLMs on the OBI visual decipherment task. In contrast to textual assessment, this task is much more complicated ({\it aligning OBI with real-world objects}), and OBIVR exhibits considerable performance with its visual grounding and reasoning capacity. 
It is on par with GPT-5.4, and outperforms GPT-4o by 60.0\%, base model ({\it Qwen3-VL-8B}) by 71.8\%. However, there is still a significant gap compared to the top-notch Gemini 3.1 Pro, which we attribute to the fundamental differences between the optimization goals and the OBI forms.

\begin{table}[t]
    \centering
    \renewcommand\arraystretch{1.0}
   \resizebox{1\linewidth}{!}{\begin{tabular}{lcccccccc}
    \toprule               
        {\bf Variant}&Stage 1&Stage 2A&Stage 2B&$\mathrm{F1^{50}_{loc}}$&$\mathrm{F1^{50}_{Joint}}$&BERTScore&LLM\\
        \midrule
        Base&\textendash&\textendash&\textendash&0.051&0.000&0.591&1.07\\
        Stage 1 only&\checkmark&\textendash&\textendash&0.722&0.458&0.607&1.88\\
        w/o Stage 1&\textendash&\checkmark&\checkmark&0.171&0.086&0.593&1.26\\
        w/o Stage 2A&\checkmark&\textendash&\checkmark&0.714&0.453&0.708&3.34\\
        w/o Stage 2B&\checkmark&\checkmark&\textendash&0.717&0.455&0.677&3.27\\
        \midrule
        {\bf OBIVR}&\checkmark&\checkmark&\checkmark&0.721&0.456&0.789&3.58\\
        \bottomrule
    \end{tabular}}
    \caption{Ablation studies on training recipes.}
    \label{abl::training}
\end{table}

\begin{figure}[t]
\centering
\includegraphics[width=\columnwidth]{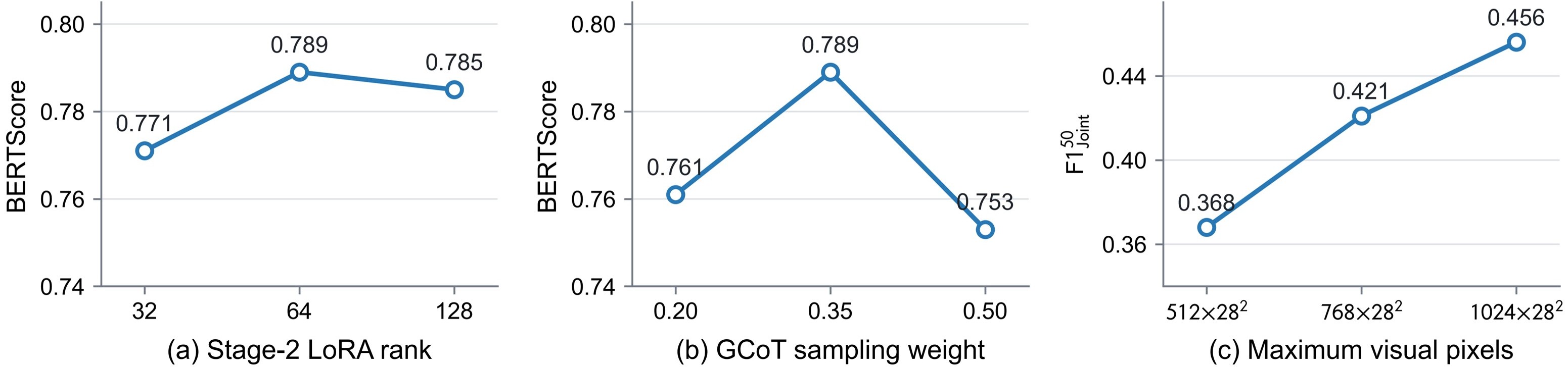} 
\caption{Impact of hyperparameters.}
\label{abl::hyper}
\end{figure}

\begin{figure*}[htbp]
\centering
\includegraphics[width=\textwidth]{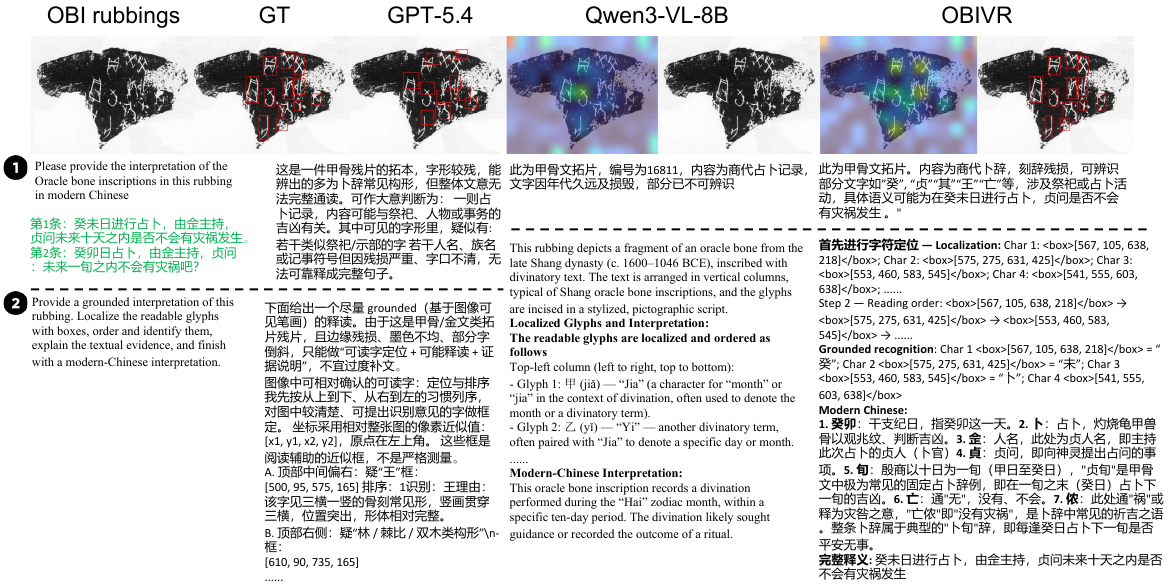} 
\caption{Demonstration of comparing MLLMs on OBI perception and interpretation.}
\label{qualitative}
\end{figure*}

\subsection{Ablation Studies}
Tab. \ref{abl::training} showcases the performance of variants on OBI recognition and interpretation tasks using different training strategies. 
Applying Stage 2 training with reading-path warm-up and joint G-CoT tuning can lead to in-average 30\% improvements on BERTScore than the Stage 1-only variant while retaining comparable grounding performance, suggesting that our training curriculum can inherit the visual judgment abilities of LMMs and provide complementary improvements in inscription-level semantic reasoning.
Moreover, we demonstrate the rationality of hyperparameter settings in Fig. \ref{abl::hyper}.

\subsection{Qualitative Analysis}
In Fig. \ref{qualitative}, our OBIVR shows more precise positioning, superior attention, and interpretational rationality. Meanwhile, we verify that the visual CoT-based prompting can significantly unleash MLLMs' OBI reasoning abilities.

\section{Conclusion}
We introduce OBI-GCoT, a large-scale OBI-oriented SFT dataset that enhances MLLMs with grounded CoT reasoning capabilities. 
This dataset provides abundant character-to-sentence annotations and is enriched with a progressive CoT reasoning structure.
Our multi-stage training strategy allows MLLMs to dynamically focus and interpret OBI sentences, mirroring expert-inspired reasoning traces. Experiments show that incorporating grammatical priors from OBIs drives a clear shift from casual exploration to efficient visual utilization, substantially outperforming existing models on multiple OBI tasks.

\section*{Acknowledgments}
This work was supported in part by the National Social Science Fund of China under Grant 24BYY005, in part by the New Generation Artificial Intelligence-National Science and Technology Major Project under Grant 2025ZD0124104 in collaboration with Shanghai Artificial Intelligence Laboratory, and in part by the Shanghai Jiao Tong University's Key Project on Intelligent Humanities under Grant ZHWK2506.


\newpage

\appendix

\section*{Appendix}

Our supplementary includes the following sections:
\begin{itemize}
    \item {\bf Additional Information of the OBI-GCoT Construction.} Details for source data, expert verification, and data statistics.
    \item {\bf Additional Details of Experimental Setup.} Details for model implementations, training settings, and metrics.
    \item {\bf More Experimental Results.} Additional performance evaluation and analysis.
    \item {\bf More Visualization.} Visualizations of the data unit in the proposed OBI-GCoT dataset as well as the results of OBI processing tasks.
    \item {\bf Limitations.} Discussion of limitations of our work.
    \item {\bf Broader Impact.} Discussion of potential societal impacts of our work.
    \item {\bf The Use of Large Language Models (LLMs).} Clarify the specific stages of the research pipeline where LLMs were employed.
    \item {\bf Prompt Templates.} Prompt for generating the visual CoT dataset and evaluating the model performance.
\end{itemize}

\section{Additional Information of the OBI-GCoT Construction}
\subsection{Detailed Information of Source Data}
{\bf OBIMD Dataset.} OBIMD \cite{li2026obimd} is the first large-scale multi-modal dataset designed to advance AI-assisted research on Oracle Bone Inscriptions (OBI). It encompasses 10,077 OBI images spanning five historical phases of the Shang Dynasty, featuring fine-grained annotations including bounding boxes of characters, missing-character placeholders, sentence-level inscription groups, Oracle sequences, Oracle outcomes, non-sentential elements, etc.

\noindent
{\bf Book \textit{Collections of Oralce Bone Inscriptions.}} The \textit{Collections of Oralce Bone Inscriptions} \cite{guomoruo}, abbreviated as Heji, is the most authoritative and comprehensive corpus in the field of oracle bone studies. Through rigorous processes of authentication, deduplication, and fragment rejoining, the book documents a total of 41,956 oracle bone pieces. 
Due to its comprehensiveness, it has become the foundational image source for numerous digitized oracle bone datasets currently available.
Currently, it remains an indispensable reference for the study of Shang Dynasty society, culture, and paleography.






\begin{figure}[t]
\centering
\includegraphics[width=\columnwidth]{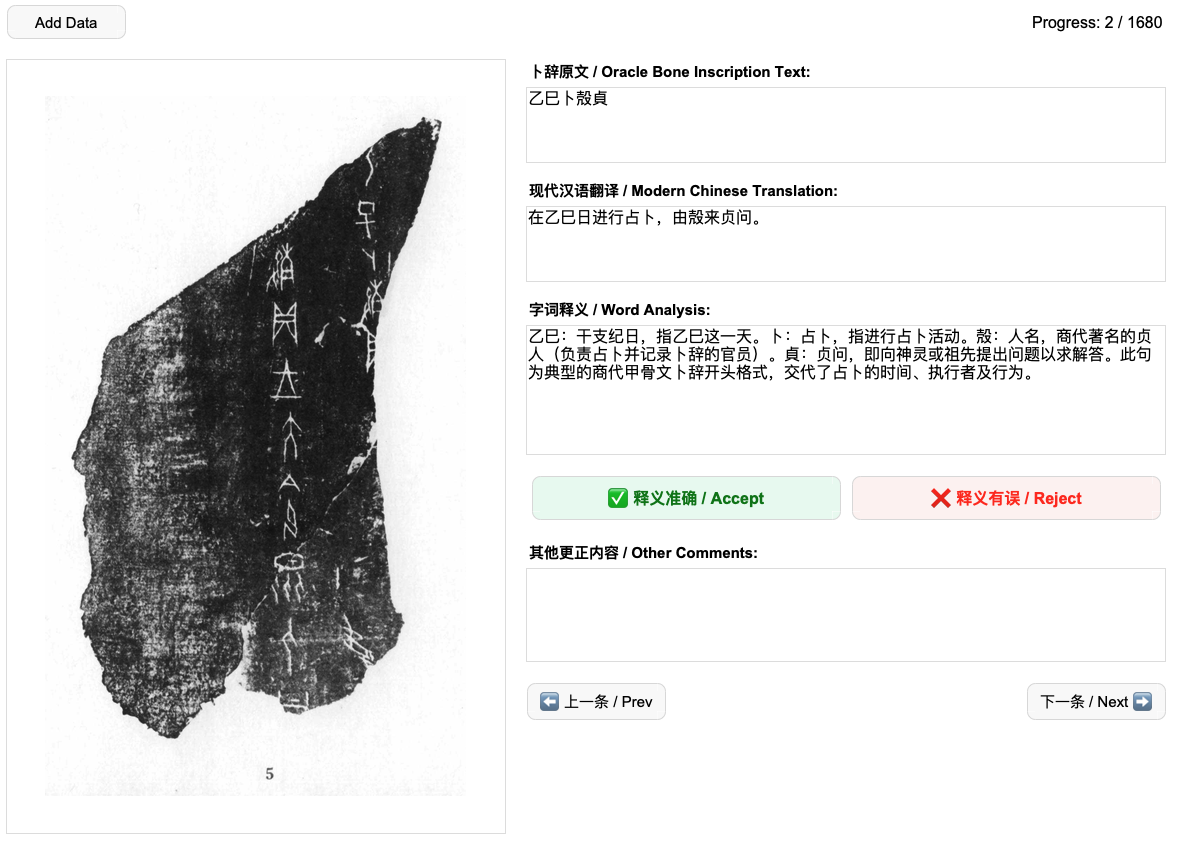}
\caption{The user interface of expert correction and refinement.}
\label{UI}
\end{figure}

\subsection{Details of Expert Verification}
Fig. \ref{UI} shows the user interface of expert verification after annotation. Four experts conducted verification on the punctuation and transcription of 18,851 OBI sentences, where they made judgments on correctness and provided suggestions for revisions. All the amendments were ultimately decided upon by two senior OBI experts.
Since OBIMD \cite{li2026obimd} was proposed as a canonical dataset, we only check the results of translating their classical Chinese into modern Chinese. 

\begin{table}[!t]
  \centering
  \resizebox{1\columnwidth}{!}{\begin{tabular}{lcccccccc}
    \toprule
    Notation&[LNC]&[L1C]&[FS]&[comma]&[LB]&[RB] &[Colon]  \\
   \midrule
    Quantity&15,430&5,711&15,278&9,530&7,879&7,874&444 \\
    \bottomrule
  \end{tabular}}
  \caption{Statistics of expert-annotated notations. `[LNC]', `[L1C]', `[FS]', `[comma]', `[LB]', `[RB]', and `[Colon]' denote {\it lacking $N$ characters}, {\it lacking 1 character}, {\it full stop}, {\it comma}, {\it left bracket}, {\it right bracket}, and {\it colon}, respectively.}
  \label{punctuating_details}
\end{table}

\subsection{Explanation of Data Statistics}
In Tab. 1 (parameters of the OBI-GCoT dataset) of the main text, the semantic completeness of the OBI rubbings in each data source is determined by: 1) {\bf For OBIMD}, we use the ``Mark'' label in the official annotations as the criterion for judgment. Those that do not equal -1, including incomplete, controversial, inconsistent information, etc., will be regarded as areas with questionable characters. 2) {\bf For self-curated set}, we directly use experts' annotations of {\it lacking 1 character} or {\it lacking $N$ characters} to count.
Here, Tab. \ref{punctuating_details} reports the punctuation statistics. This fine-grained information further facilitates the generation of the training corpus, reducing the possibility of the model hallucinating at its source while improving the accuracy of interpretation.

\section{Additional Details of Experimental Setup}
\subsection{More Implementation Details}
\label{app:implementation_details}

{\bf Backbone and Infrastructure.}
We initialize OBIVR from Qwen3-VL-8B-Instruct and adopt LoRA for both training stages. The original backbone parameters, including the vision encoder, multimodal merger, token embeddings, and language-model weights, remain
frozen. LoRA adapters are inserted into the \texttt{q\_proj}, \texttt{k\_proj}, \texttt{v\_proj}, and \texttt{o\_proj} attention projections, as well as the \texttt{gate\_proj}, \texttt{up\_proj}, and \texttt{down\_proj} MLP projections of all language-model layers. Stage 1 uses LoRA rank \(r=32\)
with scaling factor \(\alpha=64\). Stage-2 uses \(r=64\) and \(\alpha=128\). Both stages use a dropout rate of \(0.05\). No weight quantization is applied. Images are dynamically resized while preserving their aspect ratios. The minimum and maximum pixel budgets are set to \(200{,}704\) (\(256\times28^2\)) and \(802{,}816\) (\(1024\times28^2\)), respectively. All stages use BF16 precision and FlashAttention-2, while TF32 is additionally
enabled in Stage-2. Training is conducted using distributed data parallelism on two NVIDIA H200 GPUs with 141 GB of memory each. We use 8 data-loading workers in Stage 1 and 4 workers in Stage-2. The random seed is fixed to 2026 for all experiments.

\noindent
{\bf Stage-1 Training.}
Stage-1 performs domain alignment and character-level grounding using serialized bounding boxes and glyph labels. Bounding boxes are normalized to the \(0\)--\(1000\) coordinate space, and character targets are arranged in
spatial order. 
Each image contains at most 96 target objects, and the maximum multimodal sequence length is 4,096 tokens. We train Stage-1 for 3 epochs using AdamW with a learning rate of 1e-4, weight decay
\(0.01\), a cosine learning-rate schedule, and a warm-up ratio of \(0.03\). The per-GPU batch size is 2, and gradients are accumulated over 4 steps, resulting in a global batch size of \(2\times2\times4=16\). The model is evaluated every 100 optimization steps, and the checkpoint with the lowest validation loss is retained. After training, the Stage-1 LoRA adapter is merged into the backbone to provide the initialization for Stage-2.

\noindent
{\bf Stage-2A and Stage-2B Training.}
Stage-2A deploys a fresh rank-64 LoRA adapter on top of the merged Stage-1 model, which contains Counting and Existence, Region-to-Text, Text-to-Region, and Sequence Ordering tasks. We sample 80K examples per virtual epoch and train for one epoch using a learning rate of 1e-4. The per-GPU batch size is 4 with 8 gradient-accumulation steps, yielding an effective global batch size of \(2\times4\times8=64\). 
Stage-2B continues optimizing the same adapter obtained from Stage-2A rather than initializing a separate adapter. In addition to the four Stage-2A tasks, Stage 2B further incorporates Sentence Understanding, Visual CoT, and Grounded CoT. We sample 120K examples per virtual epoch and train for 1.5 epochs using a learning rate of 5e-5. The per-GPU batch size is 1 with 8 gradient-accumulation steps, giving a global batch size of \(2\times1\times8=16\). Validation is capped at 200 examples per task. 
Both Stage-2A and Stage-2B use fused AdamW with weight decay \(0.01\), a cosine learning-rate schedule, a warm-up ratio of \(0.05\), and gradient clipping with a maximum norm of \(1.0\). The maximum multimodal sequence
length is 8,192 tokens. Image and instruction tokens are masked and used as conditioning context.

\subsection{Evaluation Metrics for OBI Recognition}
{\bf Preliminary.}
We evaluate character-level OBI recognition as a joint localization and classification problem. For each image \(I_i\), let
\(\mathcal{P}_i=\{(B_p,\hat{c}_p)\}\) and
\(\mathcal{G}_i=\{(B_g,c_g)\}\) denote the predicted and ground-truth object sets, respectively, where \(B\) is a bounding box and \(c\) is its character label. All coordinates are normalized to the \(0\)--\(1000\) range. The intersection-over-union between two boxes is defined as
\begin{equation}
\mathrm{IoU}(B_p,B_g)
=\frac{|B_p\cap B_g|}
{|B_p\cup B_g|}.
\end{equation}
We report metrics at IoU thresholds
\(\tau\in\{0.50,0.75\}\). The former evaluates coarse character localization, whereas the latter imposes a stricter spatial-alignment requirement.

For each image and threshold \(\tau\), prediction--ground-truth pairs satisfying
$\mathrm{IoU}(B_p,B_g)\geq\tau$ are ranked by IoU and greedily matched in descending order. Each prediction and ground-truth instance can participate in at most one match. All counts are accumulated over the complete test set before computing the metrics. The reported results are therefore micro-averaged over character instances.

Localization matching ignores character labels and evaluates whether the model identifies the spatial extent of OBI characters. Let
\(\mathrm{TP}^{\tau}_{\mathrm{loc}}\) denote the number of one-to-one spatial matches at threshold \(\tau\). Localization precision and recall are defined as
\begin{equation}
P^{\tau}_{\mathrm{loc}}
=
\frac{\mathrm{TP}^{\tau}_{\mathrm{loc}}}
{\sum_i|\mathcal{P}_i|},
\qquad
R^{\tau}_{\mathrm{loc}}
=
\frac{\mathrm{TP}^{\tau}_{\mathrm{loc}}}
{\sum_i|\mathcal{G}_i|}.
\end{equation}
Their harmonic mean is
\begin{equation}
\mathrm{F1}^{\tau}_{\mathrm{loc}}
=
\frac{2P^{\tau}_{\mathrm{loc}}R^{\tau}_{\mathrm{loc}}}
{P^{\tau}_{\mathrm{loc}}+R^{\tau}_{\mathrm{loc}}}.
\end{equation}
This metric jointly penalizes false-positive boxes and missed characters. For example,
\(\mathrm{F1}^{50}_{\mathrm{loc}}=0.715\) indicates that the harmonic mean of localization precision and recall at IoU \(0.50\) is \(71.5\%\).

\noindent
{\bf Mean IoU of Localized Matches.}
For the spatially matched pairs, we report
\begin{equation}
\mathrm{mIoU}^{\tau}_{\mathrm{loc}}
=
\frac{1}{\mathrm{TP}^{\tau}_{\mathrm{loc}}}
\sum_i
\sum_{(p,g)\in\mathcal{M}^{\tau}_{i,\mathrm{loc}}}
\mathrm{IoU}(B_p,B_g),
\end{equation}
where \(\mathcal{M}^{\tau}_{i,\mathrm{loc}}\) is the set of localization matches for OBI image \(i\). This is a conditional mean computed only over matches that satisfy the specified threshold.

\noindent
{\bf Recognition Accuracy on Localized Characters.}
To isolate character recognition from detection failures, we measure label accuracy over the localization matches:
\begin{equation}
\mathrm{Acc}^{\tau}_{\mathrm{loc}}=\frac{\sum_i\sum_{(p,g)\in\mathcal{M}^{\tau}_{i,\mathrm{loc}}}\mathbb{I}[\hat{c}_p=c_g]}{\mathrm{TP}^{\tau}_{\mathrm{loc}}}.
\end{equation}
Character labels are compared using exact string equality. This metric answers the question, i.e., among the characters that have already been localized at IoU threshold \(\tau\), how many are recognized correctly? It therefore excludes missed characters and cannot independently represent end-to-end recognition performance.

\noindent
{\bf Joint Localization-Recognition F1.}
A prediction is considered jointly correct only when it satisfies both
\begin{equation}
\mathrm{IoU}(B_p,B_g)\geq\tau
\quad\text{and}\quad
\hat{c}_p=c_g.
\end{equation}
We perform a separate label-aware one-to-one greedy matching and obtain
\(\mathrm{TP}^{\tau}_{\mathrm{Joint}}\). Joint precision, recall, and F1 are then computed as
\begin{equation}
P^{\tau}_{\mathrm{Joint}}
=
\frac{\mathrm{TP}^{\tau}_{\mathrm{Joint}}}
{\sum_i|\mathcal{P}_i|},
\qquad
R^{\tau}_{\mathrm{Joint}}
=
\frac{\mathrm{TP}^{\tau}_{\mathrm{Joint}}}
{\sum_i|\mathcal{G}_i|},
\end{equation}
\begin{equation}
\mathrm{F1}^{\tau}_{\mathrm{Joint}}
=
\frac{
2P^{\tau}_{\mathrm{Joint}}R^{\tau}_{\mathrm{Joint}}
}{
P^{\tau}_{\mathrm{Joint}}+R^{\tau}_{\mathrm{Joint}}
}.
\end{equation}
Unlike \(\mathrm{Acc}^{\tau}_{\mathrm{loc}}\), this metric penalizes false detections, missed characters, inaccurate boxes, and incorrect labels simultaneously.

\noindent
{\bf Counting Mean Absolute Error.}
We additionally assess whether the model predicts the correct number of characters:
\begin{equation}
\mathrm{MAE}_{\mathrm{cnt}}
=
\frac{1}{N}
\sum_{i=1}^{N}
\left|
|\mathcal{P}_i|-|\mathcal{G}_i|
\right|,
\end{equation}
where \(N\) is the number of test instances.

\subsection{Evaluation Metrics for OBI Interpretation}
Given a model-generated interpretation \(\hat{Y}_i\) and its expert reference \(Y_i\), we assess interpretation quality using two objective semantic metrics, an LLM-based evaluator, and human preference-based evaluation. 
For Visual-CoT and Grounded-CoT responses, the evaluation is performed on the extracted final modern-Chinese interpretation rather than the complete reasoning trajectory, preventing response length and formatting differences from dominating semantic evaluation.

\noindent
{\bf Token Semantic Similarity.}
We utilize a pretrained Chinese Text2Vec encoder \(f_{\mathrm{T2V}}\) to map the prediction and reference into fixed-dimensional sentence representations:
\begin{equation}
\mathbf{e}^{p}_i=f_{\mathrm{T2V}}(\hat{Y}_i),
\qquad
\mathbf{e}^{r}_i=f_{\mathrm{T2V}}(Y_i).
\end{equation}
Their semantic similarity is measured by cosine similarity:
\begin{equation}
\mathrm{Token\ SS}_i
=
\frac{
\mathbf{e}^{p}_i \cdot \mathbf{e}^{r}_i
}{
\|\mathbf{e}^{p}_i\|_2
\|\mathbf{e}^{r}_i\|_2
}.
\end{equation}
We employ \texttt{shibing624/text2vec-base-chinese} and report the exact checkpoint\footnote{\url{https://huggingface.co/shibing624/text2vec-base-chinese}} to ensure reproducibility.

\noindent
{\bf BERTScore.}
BERTScore \cite{zhangbertscore} evaluates semantic similarity by leveraging contextual embeddings from pre-trained BERT models.
Given a reference sentence $x = \langle x_1, \dots, x_k \rangle$ and a candidate sentence $\hat{x} = \langle \hat{x}_1, \dots, \hat{x}_l \rangle$, their contextual embeddings are denoted as $\mathbf{x}$ and $\mathbf{\hat{x}}$. BERTScore computes the Recall ($R_{\text{BERT}}$), Precision ($P_{\text{BERT}}$), and $F1$-measure ($F_{\text{BERT}}$) based on cosine similarity:
\begin{equation}
\begin{aligned}
        R_{\text{BERT}} &= \frac{1}{|x|} \sum_{x_i \in x} \max_{\hat{x}_j \in \hat{x}} \mathbf{x}_i^\top \mathbf{\hat{x}}_j, \\
        P_{\text{BERT}} &= \frac{1}{|\hat{x}|} \sum_{\hat{x}_j \in \hat{x}} \max_{x_i \in x} \mathbf{x}_i^\top \mathbf{\hat{x}}_j, \\
        F_{\text{BERT}} &= 2 \cdot \frac{P_{\text{BERT}} \cdot R_{\text{BERT}}}{P_{\text{BERT}} + R_{\text{BERT}}}
\end{aligned}
\end{equation}

\begin{table}[t]
\centering
\small
\begin{tabular}{cl}
\toprule
Score & Evaluation criterion \\
\midrule
1 &
\begin{minipage}[t]{0.82\linewidth}
\textbf{Incorrect.} Both the character reading and the modern interpretation are incorrect, unrelated to the reference, or dominated by fabricated content. No central proposition of the inscription is recovered.
\end{minipage}
\\[2mm]

2 &
\begin{minipage}[t]{0.82\linewidth}
\textbf{Largely incorrect.} The response contains a small number of correct characters, keywords, or generic OBI expressions, but the transcription is largely unreliable and the central interpretation is incorrect. Major entities, events, temporal expressions, ritual objects, or divination outcomes are missing or hallucinated.
\end{minipage}
\\[2mm]

3 &
\begin{minipage}[t]{0.82\linewidth}
\textbf{Partially correct.} The response recovers a meaningful portion of the character sequence or the general topic of the inscription, but contains at least one substantive transcription or semantic error. Alternatively, one component is mostly correct while the other remains incomplete or unreliable.
\end{minipage}
\\[2mm]

4 &
\begin{minipage}[t]{0.82\linewidth}
\textbf{Mostly correct.} The key characters and the central meaning are correctly recovered. The response may contain minor omissions, nonessential character errors, accepted orthographic variations, or imprecise contextual explanations, but these do not alter the principal event, participants, temporal information, polarity, or divination outcome.
\end{minipage}
\\[2mm]

5 &
\begin{minipage}[t]{0.82\linewidth}
\textbf{Fully correct.} Both the character-level reading and the modern interpretation agree with the expert reference in all essential respects. The response correctly preserves the central event, relevant participants, temporal or calendrical information, ritual object or action, quantity, and polarity when present, without substantive hallucination.
\end{minipage}
\\
\bottomrule
\end{tabular}
\caption{Five-level rubric used for LLM-based evaluation of OBI interpretation.}
\label{tab:llm_judge_rubric}
\end{table}

\begin{table}[!t]
  \centering
  \resizebox{1\columnwidth}{!}{\begin{tabular}{lcccc}
    \toprule
    Metric\textbackslash Model&GPT-5.2&Qwen3.7-Max&Avg.&Experts  \\
   \midrule
    GPT-5.2&\textendash&\textendash&\textendash&\textendash \\
    Qwen3.7-Max&0.9577&\textendash&\textendash&\textendash \\
    Avg.&0.9858&0.9661&\textendash&\textendash \\
    Experts&0.9478&0.9443&0.9457&\textendash \\
    \bottomrule
  \end{tabular}}
  \caption{Robustness of LLM judge strategy. We report the Spearman's Rank Correlation Coefficient (SRCC) between different LLM judges and experts.}
  \label{LLM_robustness}
\end{table}

\begin{figure*}[t]
\centering
\includegraphics[width=1\textwidth]{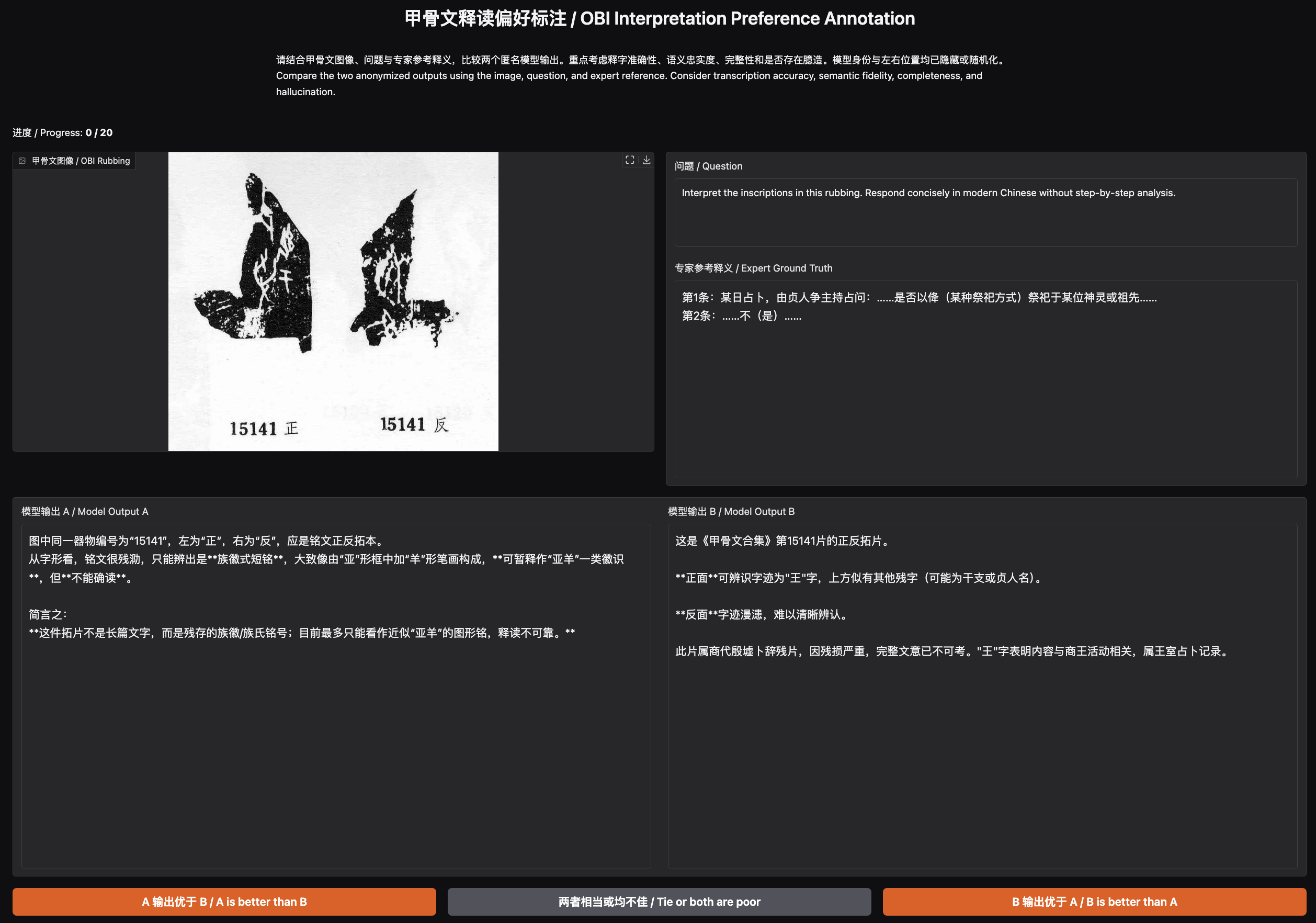}
\caption{Screenshot of the bilingual user interface for preference data collection.}
\label{preference_UI}
\end{figure*}

\noindent
{\bf LLM Judge Rubric.}
Automatic similarity metrics cannot reliably determine whether a prediction preserves philologically important elements. We thereby employ an LLM evaluator to assess both character-level fidelity and inscription-level semantic correctness.

For each instance, the judge receives the original question \(Q_i\), the expert transcription \(T_i\), the reference modern-Chinese interpretation \(Y_i\), and the anonymized model response \(\hat{Y}_i\):
\begin{equation}
J_i=g_{\phi}\left(Q_i,T_i,Y_i,\hat{Y}_i\right), \qquad
J_i\in\{1,2,3,4,5\},
\end{equation}
where \(g_{\phi}\) denotes the fixed judge model. Model identities are concealed from the judge. The final score is
\begin{equation}
\mathrm{LLM}_{\mathrm{Judge}}=\frac{1}{N}
\sum_{i=1}^{N}J_i.
\end{equation}
To mitigate scoring ambiguity, we use a discrete rubric with explicit anchors and report the score on the \(1\)--\(5\) scale, shown in Tab. \ref{tab:llm_judge_rubric}. We further conduct experiments to demonstrate the robustness of LLM judge strategy in Tab. \ref{LLM_robustness}. Specifically, we explore the scores from GPT-5.2 \cite{gpt52}, Qwen3.7-Max \cite{qwen37}, their averaged score, and an expert panel. A three-expert panel is recruited and is given the same rubric as the LLMs.

We independently sample a subset of model responses for robustness evaluation. We define high inter-judge correlation as a Spearman's Rank Correlation Coefficient (SRCC) greater than \(0.70\) and assume an expected correlation of \(0.80\). Using Fisher's \(z\)-transformation, the required sample size is estimated as:
\begin{equation}
n=3+\left[\frac{z_{1-\alpha/2}+z_{1-\beta}}{\operatorname{arctanh}(\rho_1)-\operatorname{arctanh}(\rho_0)}\right]^2,
\end{equation}
where \(\rho_0=0.70\), \(\rho_1=0.80\), \(\alpha=0.05\), and the statistical power is \(1-\beta=0.90\). This calculation yields approximately \(n=200\) independent paired observations. Because the judge scores are discrete ordinal values with frequent ties, we conservatively increase the sample size by \(25\%\) and evaluate 250 instances. For a total 14 models, we sample 3,500 LLM ratings for correlation calculation at last. In Tab. \ref{LLM_robustness}, we observe a extremely high correlation between LLMs' ratings and expert ratings, demonstrating the suitability of applying LLM judges in the assessment of OBI interpretation.
Finally, we choose GPT-5.2 as our judge model, considering its economic efficiency and stability.



\begin{figure*}[t]
\centering
\includegraphics[width=.9\textwidth]{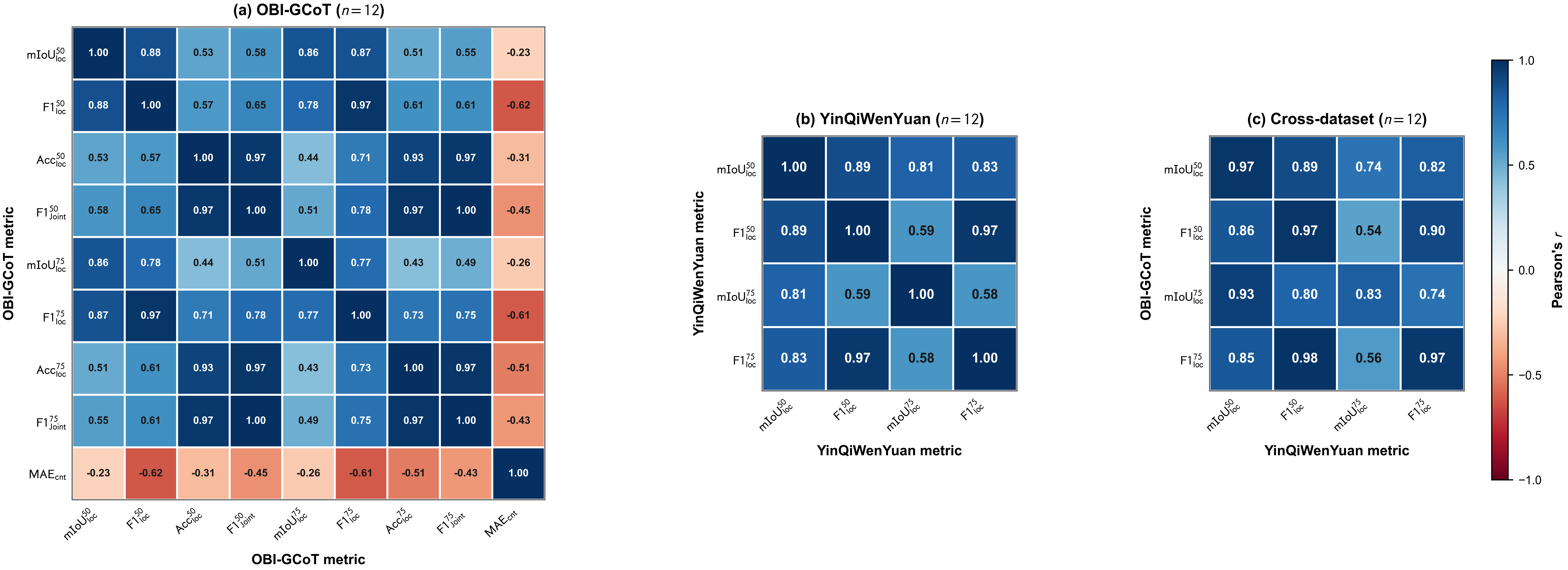}
\caption{Pearson's correlation between metrics in the OBI recognition task. We report inner-dataset ((a) and (b)) and cross-dataset (c) correlations.}
\label{recognition-correlations}
\end{figure*}

\begin{figure*}[t]
\centering
\includegraphics[width=.8\textwidth]{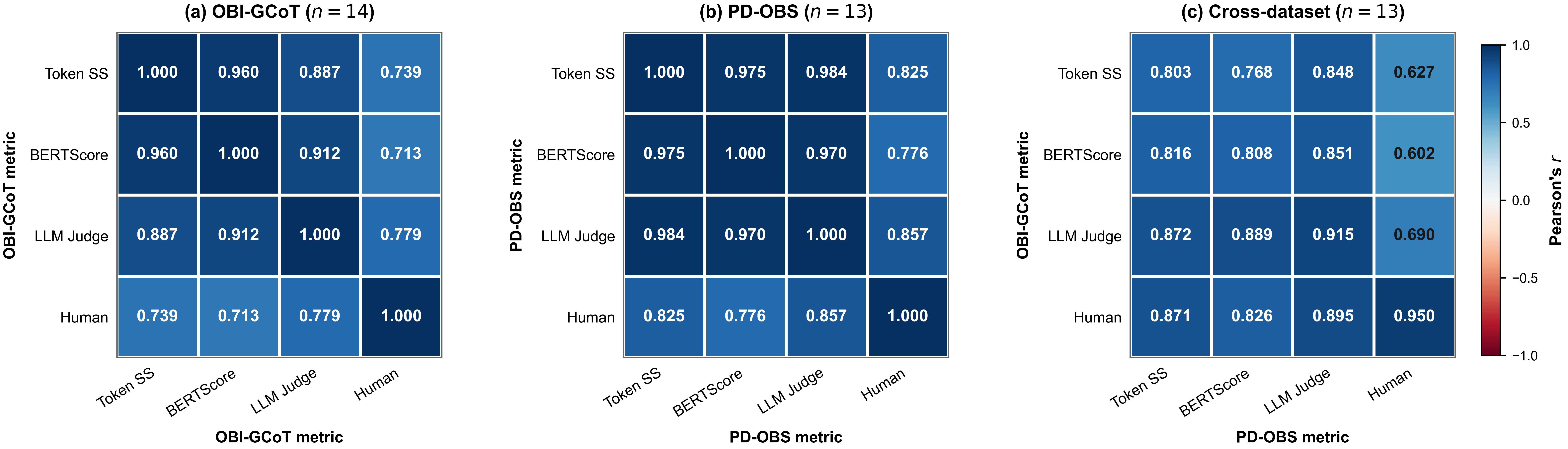}
\vspace{-1em}
\caption{Pearson's correlation between metrics in the OBI interpretation task. We report inner-dataset ((a) and (b)) and cross-dataset (c) correlations.}
\label{interpretation-correlations}
\end{figure*}

\noindent
{\bf Human Evaluation.}
Considering the potentially high subjective variance in evaluating OBI interpretation using continuous and discrete ratings \cite{chen2026oracle,wu2026explainable}, we adopt a preference-based scoring strategy inspired by Arena-like LLM benchmarks \cite{zheng2023judging,chen2025can}. Specifically, we invited three OBI experts to participate in this preference voting experiment for interpretation. The user interface is shown in Fig. \ref{preference_UI}, where experts are instructed to compare the model's output and vote for the better one. To avoid subjective bias towards the models themselves, in each round, we only provide the generated OBI interpretation while concealing the specific model from which it originated. Two interpretations are randomly sampled, and then experts compare them side-by-side and vote for the preferred one. We also add a neutral button, i.e., “it’s a tie” or “both are bad”, for ambiguous pairs and failed scenarios.
To translate pairwise comparisons into ranking, we use the Elo score \cite{elo1967proposed}.
For the 14 evaluated models, we considered all 91 unordered model pairs and sampled 200 distinct test instances per pair, yielding 18,200 unique comparisons.
All models were initialized with an Elo rating of 1,500, and ties contributed 0.5 to each model.

\begin{table}[!t]
  \centering
  \resizebox{1\columnwidth}{!}{\begin{tabular}{lcc}
    \toprule
    Model&$\mathrm{R}_{JSON}$&$\mathrm{R}_{PF}$ \\
   \midrule
    GPT-4o \cite{hurst2024gpt}&1.0000&0.0000\\
    GPT-5.4 \cite{gpt54}&0.9910&0.0022\\
    Gemini 2.5 Flash \cite{comanici2025gemini}&0.9562&0.5062\\
    Gemini 3.1 Pro \cite{gemini31pro}&1.0000&0.0000\\
    Claude Opus 4.7 \cite{claude47opus}&1.0000&0.0292\\
    \midrule
    GLM-5V-Turbo \cite{zeng2026glm}&0.6801&0.1145\\
    MiniMax-M3 \cite{minimaxm3}&1.0000&0.0393\\
    Kimi-K2.6 \cite{kimi26}&0.0170&0.7616\\
    Qwen3.5-397B-A17B \cite{qwen35}&1.0000&0.1582\\
    Qwen3-VL-32B \cite{bai2025qwen3}&1.0000&0.0684\\
    Qwen3-VL-8B \cite{bai2025qwen3}&1.0000&0.1919\\
    \midrule
    OBIVR (Ours)&0.9966&0.0034\\
    \bottomrule
  \end{tabular}}
  \caption{Rates of strict JSON format ($\mathrm{R}_{JSON}$) and parse failure ($\mathrm{R}_{PF}$) in the OBI recognition task of the OBI-GCoT dataset.}
  \label{parse_failure}
\end{table}

\begin{figure*}[t]
\centering
\includegraphics[width=.75\textwidth]{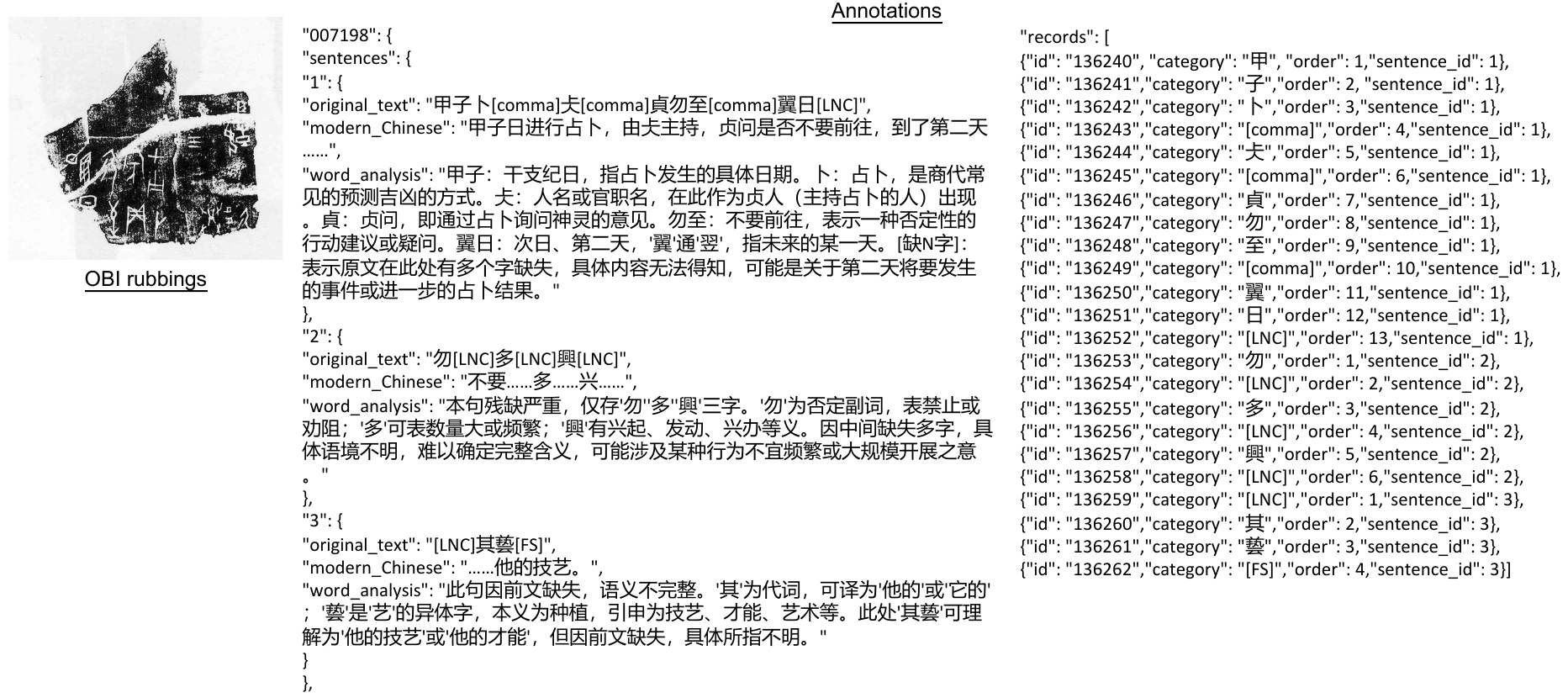}
\caption{An example of annotation for an OBI rubbings in the OBI-GCoT. We have omitted the lengthy system prompt here.}
\label{data-card}
\end{figure*}

\section{More Experimental Results}
{\bf Failure Analysis.}
Apart from the OBI recognition failure caused by the model's own perceptual performance, we also investigated coordinate parsing errors arising from the model's output format.
As shown in Tab. \ref{parse_failure}, most MLLMs, including our OBIVR, satisfy strict JSON output requirements, while Kimi-K2.6 and GLM-5V-Turbo have severe limitations with many blank outputs. From the perspective of parse failure, our OBIVR achieves good output stability comparable to top-tier MLLMs such as GPT-5.4 and Gemini 3.1 Pro, significantly surpassing open-source MLLMs and demonstrating its practical applicability.

\noindent
{\bf Correlation Analysis.} Fig. \ref{recognition-correlations} and Fig. \ref{interpretation-correlations} show Pearson's correlation between metrics in the OBI recognition and OBI interpretation tasks, respectively. We can observe that the recognition metrics exhibit a clear block-wise correlation structure. The localization performance is highly consistent across IoU thresholds, while the correlations between pure localization quality and recognition accuracy are only moderate, generally ranging from \(0.43\) to \(0.71\), suggesting their relative independence.
Similar results can be found in the YinQiWenYuan dataset, demonstrating the consistency and robustness of our adopted metrics.

For OBI interpretation, the objective interpretation metrics are strongly correlated within each dataset. On OBI-GCoT, Token Semantic Similarity and BERTScore yield \(r=0.960\). Their correlations with the LLM judge are also high, reaching \(r=0.887\) and \(r=0.912\), respectively. However, their agreement with human preference is comparatively weaker: \(r=0.739\) for Token Semantic Similarity and \(r=0.713\) for BERTScore. The LLM judge exhibits the strongest association with human evaluation among the automatic metrics (\(r=0.779\)). This suggests that embedding-based metrics effectively capture broad semantic overlap, whereas an instruction-based judge better reflects the combined effects of transcription correctness, historical-semantic fidelity, completeness, and hallucination.


\section{More Visualization}
\begin{figure*}[t]
\centering
\includegraphics[width=.8\textwidth]{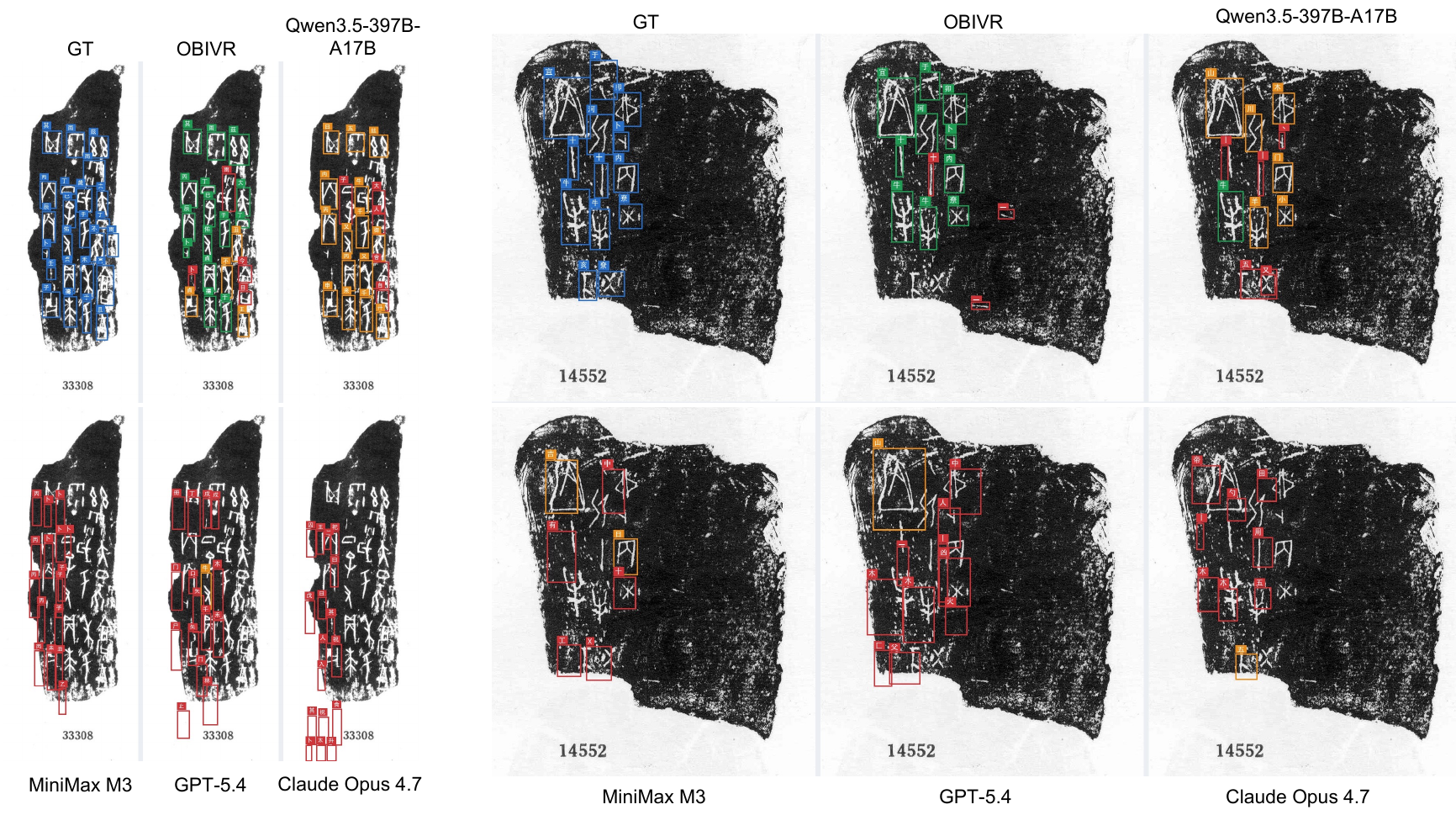}
\caption{Comparison of OBI recognition results among different models. The blue {\it bbox} denotes the ground-truth. The green, orange, red {\it bbox} respectively represent the cases where the character type and the area are both correct, the character type is incorrect but the area is correct, and both the character type and the area are incorrect.}
\label{recognition-vis}
\end{figure*}

\begin{figure*}[t]
\centering
\includegraphics[width=.8\textwidth]{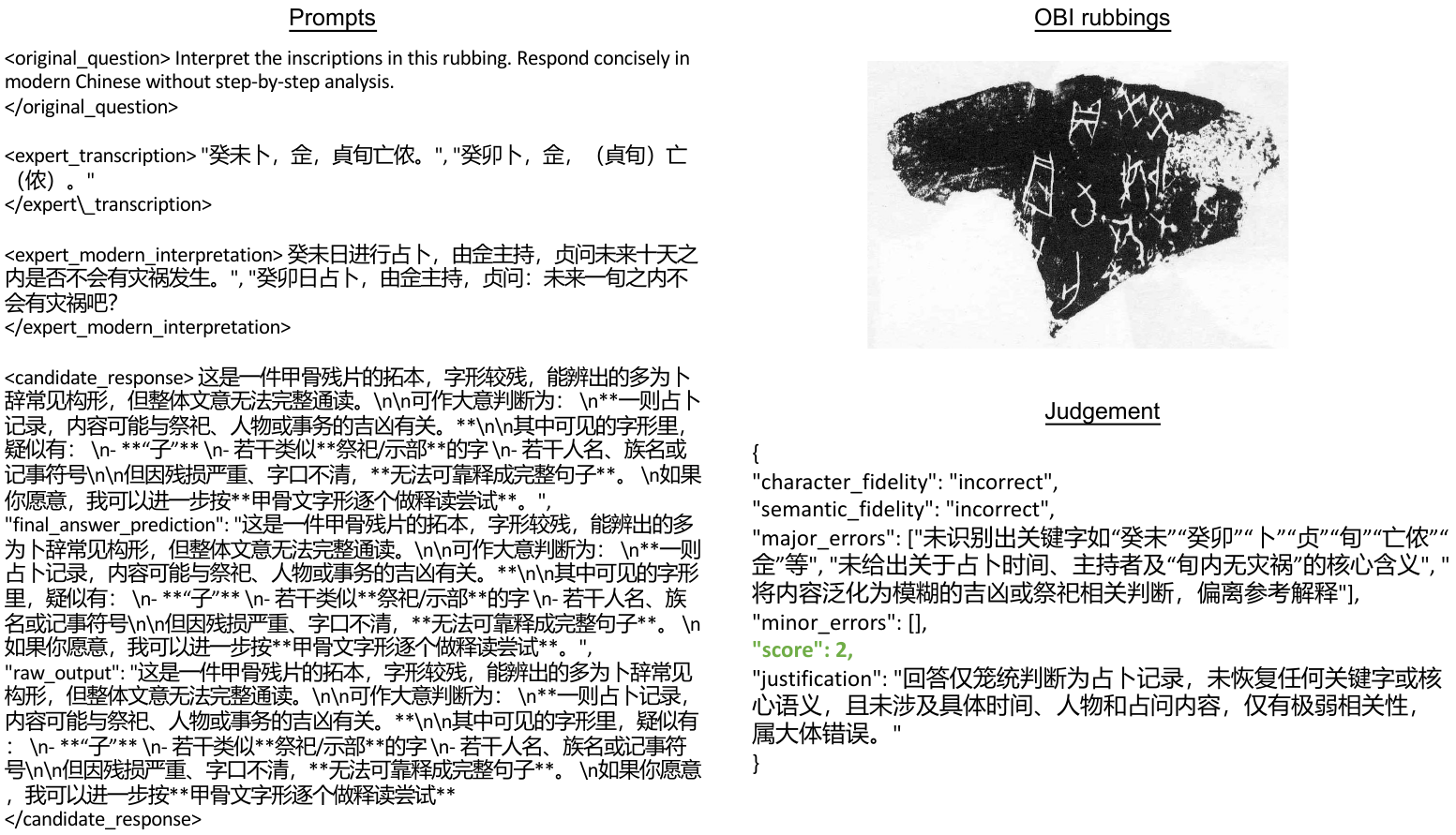}
\caption{An example of the scoring process of the LLM judge.}
\label{LLM-judge}
\end{figure*}

\noindent
We provide a visualization of the data unit in the OBI-GCoT dataset in Fig. \ref{data-card}. Fig. \ref{recognition-vis} shows the OBI recognition results of OBIVR, Qwen3.5-397B-A17B, MiniMax M3, GPT-5.4, and Claude Opus 4.7.
Fig. \ref{LLM-judge} illustrates a scoring process of the LLM judge.



\section{Limitations}
In scenarios where the input OBI image contains a large and dense quantity of characters or a single OBI rubbing contains multiple sentences, OBIVR may have difficulty identifying the relevant areas or segmenting individual sentences to answer questions.

Our data pipeline inherits the limitations of utilizing Qwen 3.7-Plus API \cite{qwen37plus}. (1) Accuracy and Misinformation: The modern Chinese interpretation of the classical Chinese text translated from OBI may not always be accurate, which could lead to the spread of misinformation in both the dataset and trained models.
To mitigate this, we have applied comprehensive expert inspection as full-process supervision to improve content quality. (2) Bias and Fairness: During LLM-assisted modern Chinese translation, we eliminated the unnecessary contextual information and retained the core meaning to ensure the purity of the corpus, providing a fair testbed for the subsequent evaluation experiments.

\section{Broader Impact}
Our work may contribute positively to the preservation, study, and dissemination of oracle bone inscriptions (OBIs), an important but highly specialized form of cultural heritage. 
By combining character-level grounding with explicit reading-path reasoning, the proposed dataset OBI-GCoT and OBIVR framework can help scholars locate relevant visual evidence, organize inscriptional sequences, and obtain preliminary interpretations more efficiently. 
The spatially grounded reasoning process also makes model outputs more traceable than direct answer generation, supporting applications in digital archives, education, museum exhibitions, and other low-resource paleographic research. 

Nevertheless, several risks should be recognized. 
OBI interpretation often involves damaged glyphs, competing scholarly hypotheses, and historically contingent conventions. 
Therefore, a fluent model output may be mistakenly treated as an authoritative reading even when its localization or interpretation is incorrect. 
Grounding improves auditability but does not guarantee historical validity. 
Moreover, biases in source collections, image quality, character coverage, annotation conventions, and preferred transcriptions may cause the model to underrepresent rare glyphs or alternative scholarly interpretations. 
We therefore position OBIVR as a research and decision-support tool rather than a replacement for paleographers.

\section{The Use of Large Language Models}
While preparing this manuscript, we admit that we have utilized Large Language Models (LLMs) as a general-purpose assistive tool. Specifically, we used LLMs to edit and polish a small part of the wording, increase clarity, and conduct thorough grammar checks. The models were also used to ensure that our wording and word choices were colloquial and aligned with accepted scientific discourse.

\newpage

\section{Prompt Templates}
In this section, we show the prompt templates used during the construction of the OBI-GCoT dataset and experiments.

\noindent
{\bf Prompt Template for the Translation from Classical Chinese to Modern Chinese.}
\begin{tcolorbox}[boxrule=1.25pt]
\small
PROMPT\_TEMPLATE\_IN\_ENGLISH = r""" \\
You are an expert in ancient Chinese, oracle bone inscription philology, and Shang-dynasty divination texts. The user input is an expert-provided transcription or scholarly reading of an oracle bone inscription. Your task is to translate this transcription into fluent modern Chinese and provide a philological analysis.\\

Follow these requirements strictly:\\
   - Translate only the information supported by the provided transcription.\\
   - Do not invent missing characters, people, events, causal relations, or historical context.\\
   - Produce a fluent and grammatically natural Modern Chinese translation while preserving the meaning of the source text.\\
   - Both “translation” and “analysis” must be written in Modern Chinese.\\

Use exactly the following schema:\\
\{\\
  "translation": "A faithful, fluent, and grammatically natural Modern Chinese translation",\\
  "analysis": "A source-ordered analysis of key words, syntax, oracle-bone usage, and uncertainties"\\
\}\\
"""

\end{tcolorbox}

\newpage
\noindent
{\bf Prompt Template for Different OBI Recognition and Interpretation Tasks.}
\begin{tcolorbox}[boxrule=1.25pt]
\small
PROMPT\_TEMPLATE\_FOR\_OBI\_RECOGNITION = r""" \\
Please locate all oracle bone script characters in the image. Output a strict JSON array; each item should only contain "label" and "bbox\_2d", where "label" must be fixed as "Oracle Bone Character". The bbox\_2d format is [xmin, ymin, xmax, ymax], with the coordinates normalized relative to the original image to 0-1000.\\
"""\\
\\

PROMPT\_TEMPLATE\_FOR\_GENERAL\\ \_OBI\_INTERPRETATION= r""" \\
Please interpret the oracle bone inscriptions in this rubbing. Return only a concise modern-Chinese interpretation enclosed by <INTERPRETATION> and </INTERPRETATION>, without a reasoning trace.\\
"""\\
\\

PROMPT\_TEMPLATE\_FOR\_VISUAL\_CoT\\ \_OBI\_INTERPRETATION= r"""\\
What is the meaning of this oracle bone inscription? Please think step by step and provide the bounding box coordinates of the regions that can help you answer the question.
"""\\
\\

PROMPT\_TEMPLATE\_FOR\_GROUNDED\_CoT\\ \_OBI\_INTERPRETATION= r""" \\
Provide a structured grounded interpretation of this oracle-bone rubbing. First create an unordered region inventory, then reconstruct the expert reading path over its region identifiers. Return exactly these segments in order: \\
<GROUNDING>, \\
<READING\_PATH>, \\
<GLYPH\_ALIGNMENT>, \\
<TRANSCRIPTION>, \\
<ANALYSIS>\\
, and <INTERPRETATION>. \\
In <GROUNDING>, use <REGION>Rk <box>[xmin, ymin, xmax, ymax]</box></REGION>. In <READING\_PATH>, reference only region identifiers. In <GLYPH\_ALIGNMENT>, use <ALIGN>Rk = character</ALIGN>. Coordinates must be normalized to 0–1000.\\
"""

\end{tcolorbox}

\noindent
{\bf Prompt Template for LLM Judge.}
\begin{tcolorbox}[boxrule=1.25pt]
\footnotesize
<SYSTEM\_PROMPT>\\
You are an expert evaluator of oracle bone inscription (OBI) transcription and interpretation.
Your task is to evaluate a candidate response against an expert reference. Assess whether the candidate correctly identifies the key OBI characters and provides a transcription/interpretation consistent with the expert reference. You must assess substantive correctness rather than lexical overlap, writing style, response length, or model identity.\\

<Five-level scoring rubric>:\\
Score 1 — Incorrect:\\
Both the character reading and the interpretation are incorrect, unrelated to the reference, or dominated by fabricated content. No central proposition is recovered.\\

Score 2 — Largely incorrect:\\
The response contains isolated correct characters, keywords, or generic OBI expressions, but the transcription is largely unreliable and the central interpretation is incorrect. Multiple major errors or unsupported claims are present.\\

Score 3 — Partially correct:\\
The response recovers a meaningful portion of the transcription or the general topic, but contains at least one major transcription or semantic error. This score also applies when one component is mostly correct while the other remains substantially incorrect or incomplete.\\

Score 4 — Mostly correct:\\
The key characters and central interpretation are correct, but the response contains minor errors, limited omissions, or imprecise contextual explanations. No error changes the principal event, participants, temporal information, polarity, or outcome.\\
\end{tcolorbox}

\noindent
{\bf Prompt Template for LLM Judge (Continued part).}
\begin{tcolorbox}[boxrule=1.25pt]
\footnotesize
Score 5 — Fully correct:\\
Both the character-level reading and the modern interpretation agree with the expert reference in all essential respects. There are no substantive hallucinations or meaning-changing errors.\\

Scoring constraints:\\
- Use integer scores only: 1, 2, 3, 4, or 5.\\
- Do not penalize concise answers when they satisfy the question.
- Do not require exact lexical overlap.
- If the transcription is correct but the central meaning is wrong, the score cannot exceed 3.
- Judge only the content requested by the original question.

Perform the comparison internally. Do not provide a long reasoning trace. Return exactly one valid JSON object and no Markdown fences.\\

<Required JSON Schema>:\\
\{
  "character\_fidelity": "not\_required | incorrect | partial | correct",\\
  "semantic\_fidelity": "incorrect | partial | correct",\\
  "major\_errors": ["Brief description of the substantive error"],\\
  "minor\_errors": ["Brief description of a non-substantive error"],\\
  "score": 1,\\
  "justification": "A concise evidence-based explanation of the assigned score."\\
\}\\
\end{tcolorbox}

\begin{tcolorbox}[boxrule=1.25pt]
\small
USER\_PROMPT\_TEMPLATE = r""" \\
Evaluate the following candidate response according to the OBI interpretation rubric.\\

<original\_question>\\
\{question\}\\
</original\_question>\\

<expert\_transcription>\\
\{reference\_transcription\}\\
</expert\_transcription>\\

<expert\_modern\_interpretation>\\
\{reference\_interpretation\}\\
</expert\_modern\_interpretation>\\

<candidate\_response>\\
\{prediction\}\\
</candidate\_response>\\

Additional instructions:\\
1. Treat the expert transcription and interpretation as the evaluation reference.\\
2. Compare the candidate with the reference semantically rather than by exact wording.\\
3. Identify only concrete errors supported by the comparison.\\
4. Assign exactly one integer score from 1 to 5.\\
5. Return only the required JSON object.\\
"""
\end{tcolorbox}

\end{document}